\documentclass[11pt]{article}
\usepackage[margin=1in]{geometry}
\usepackage[utf8]{inputenc}
\DeclareUnicodeCharacter{03C0}{\ensuremath{\pi}}

\usepackage{mzpreamble}

\usepackage{natbib}
\usepackage{algorithm}
\usepackage{algpseudocode}
\usepackage{float}

\renewcommand{\S}{\mathcal{S}}
\newcommand{\A}{\mathcal{A}}
\newcommand{\PiSD}{\Pi_{\mathrm{SD}}}
\newcommand{\PiSR}{\Pi_{\mathrm{SR}}}
\newcommand{\Bhat}{\widehat{B}}

\newcommand{\tvnorm}[1]{\left\Vert #1\right\Vert_{\mathrm{TV}}}
\newcommand{\Top}{\mathcal{L}}
\newcommand{\Qop}{\mathcal{T}}
\newcommand{\lgf}{\ell}
\newcommand{\Pinf}{\overline{P}}
\newcommand{\tO}{\widetilde{O}}
\newcommand{\qref}{q_{\mathrm{ref}}}
\newcommand{\qout}{q_{\mathrm{out}}}
\newcommand{\Kdev}{K_{\textup{D}}}

\renewcommand{\vref}{v_{\mathrm{ref}}}

\newcommand{\Kerr}{\kappa}

\newcommand{\Sol}{\mathcal{Z}}
\newcommand{\dist}{\mathrm{dist}}
\newcommand{\Dstar}{D_{*}}
\newcommand{\Ddetmax}{D_{\mathrm{det}}}
\newcommand{\tunif}{t_{\mathrm{unif}}}
\newcommand{\ext}{J}
\newcommand{\Mop}{M}
\newcommand{\thit}{t_{\mathrm{hit}}}

\newcommand{\conv}{\mathrm{conv}}

\newcommand{\pihat}{\widehat{\pi}}

\newcommand{\sch}{\mathcal{E}}
\newcommand{\hs}{\tilde{h}^\star}

\newcommand{\SAVIAplus}{\textnormal{SAVIA+}}
\newcommand{\Algname}{\textnormal{SHARP}}

\algrenewcommand{\algorithmicrequire}{\textit{Input:}}
\algrenewcommand{\algorithmicensure}{\textit{Output:}}
\algnewcommand{\LeftComment}[1]{\(\triangleright\) #1}

\title{Optimal Model-Free Learning in Average-Reward MDPs via Bellman Sharpness}

\usepackage{authblk}
\author{Matthew Zurek}
\author{Yudong Chen}
\affil{Department of Computer Sciences, University of Wisconsin--Madison\\\vspace{0.8em}
\texttt{matthew.zurek@wisc.edu}\quad\texttt{yudongchen@cs.wisc.edu}}

\date{}

\begin{document}
\maketitle

\begin{abstract}
We study model-free policy learning in average-reward MDPs with a generative model.
Our algorithm finds an $\varepsilon$-optimal policy using $\widetilde{O} \bigl(SA\bigl[(\spannorm{h^{\star}}+1)\varepsilon^{-2} + \Kerr^{2}\varepsilon^{-1}\bigr]\bigr)$ samples and $O(SA)$ space, where $\spannorm{h^\star}$ is the span of an optimal Bellman solution and $S,A$ are the state and action space sizes.
Here $\Kerr$ is the condition number appearing in a \emph{Bellman sharpness} condition that bounds distance from the Bellman solution set in terms of the Bellman residual.
We show that Bellman sharpness is related to many common MDP complexity measures.
For MDPs with uniform mixing times bounded by $\tunif$, we have $\Kerr \leq O(\tunif)$, yielding the first minimax-optimal model-free algorithm for this well-studied class when $\varepsilon \leq \tunif^{-1}$. We further show that $\Kerr$ is bounded by a uniform deviation time in any unichain MDP, and also under classical multistep span contractivity.
The Bellman sharpness conditioning can additionally be bounded in an instance-specific way for any fixed weakly communicating MDP, implying instance-dependent span-based rates for small $\varepsilon$.
Our algorithm improves existing model-free approaches with reference-based variance reduction, requires no prior knowledge of complexity parameters, and is adaptive to the value of the Bellman sharpness conditioning.
Further demonstrating the broader applicability of Bellman sharpness, we show it also implies geometric nonasymptotic convergence guarantees with exact Bellman evaluations for both relaxed value iteration and a restarted Halpern iteration.
\end{abstract}

\section{Introduction}
The sample complexity of policy learning with a generative model is one of the most fundamental and well-studied problems in the theory of reinforcement learning (RL). For average-reward MDPs, the minimax complexity of computing an $\varepsilon$-optimal policy has been resolved, requiring $\widetilde{\Theta}(SA\tunif \varepsilon^{-2})$ samples for MDPs with uniform mixing time bounded by $\tunif$ \citep{wang_optimal_2024}, and $\widetilde{\Theta}(SAH \varepsilon^{-2})$ samples for the more general class of weakly communicating MDPs with optimal bias span bounded by $H$ \citep{zurek_spanbased_2024}. 
However, all known minimax-optimal algorithms in either of these settings are \emph{model-based}, meaning they form an estimate of the transition kernel and in particular require $\omega(SA)$ memory.
\emph{Model-free} algorithms instead only maintain state-action vectors and consume $O(SA)$ space.
Model-free algorithms are a major topic of study, both because they can scale to the largest tabular problems, and also because they form the prototypes of many high-dimensional deep RL methods.
In the discounted setting, model-free algorithms achieve the minimax sample complexity \citep{sidford_nearoptimal_2018, jin_truncated_2024}. 
In contrast, in the average-reward setting there remains a gap, as the best existing model-free algorithm instead requires $\widetilde{O}(SA (H^2 + 1)\varepsilon^{-2})$ samples \citep{lee_nearoptimal_2025}.

\subsection{Our contributions}
In this work we develop the first model-free algorithm to achieve the minimax sample complexity for learning an $\varepsilon$-optimal policy in an average-reward MDP, when $\varepsilon$ is sufficiently small.
Our algorithm is named \Algname{}, which stands for \textbf{Sh}aping for \textbf{A}verage \textbf{R}eward \textbf{P}lanning.
It has a cost of $\widetilde{O} \left(SA \left[\frac{\spannorm{h^\star} + 1}{\varepsilon^2} + \frac{\Kerr^2}{\varepsilon}\right]\right)$ samples, 
where $\Kerr \geq 1$ is a condition number appearing in a \emph{Bellman sharpness} condition.
For the Bellman operator $\Qop$, Bellman sharpness bounds the distance from the set $\Sol_r = \{z : \spannorm{\Qop z - z} = 0\}$ of Bellman solutions in terms of the Bellman residual:
\begin{equation*}
    \inf_{z \in \Sol_r} \spannorm{z - q} \leq \Kerr \spannorm{\Qop q - q} \qquad \text{for any $q \in \R^{SA}$}.
\end{equation*}
For the well-studied class of uniformly mixing MDPs, we show that $\Kerr \leq O(\tunif)$ where $\tunif$ is the uniform mixing time. Consequently \Algname{} is minimax-optimal over this MDP class when $\varepsilon \leq \widetilde{O}(\tunif^{-1})$.
We additionally show $\Kerr$ is bounded in terms of a uniform deviation parameter $\Dstar$ which is finite in all unichain MDPs and has $\Dstar \leq O(\tunif)$.  Also, whenever the MDP satisfies multistep span contraction \citep{federgruen_contraction_1978}, the contraction parameters yield a bound on $\Kerr$ (see Subsection \ref{sec:multistep_analyses}).
In fact $\Kerr$ is finite in all weakly communicating MDPs, but in the worst case the bound can be large (depending on the gap between the optimal and largest suboptimal gains---see Proposition \ref{prop:global-error-bound_quantitative}) and in particular is not bounded in terms of $\spannorm{h^\star}$, so this does not establish a span-based minimax bound and is less strong than our results in the aforementioned settings.
However, our algorithm requires no prior parameter knowledge to run, so it is adaptive to the weakly communicating MDPs where the Bellman sharpness conditioning parameter $\Kerr$ is smaller.
This includes MDPs where there exists some irreducible gain-optimal policy (see Lemma \ref{lem:irreducible_sharpness}).
We also show that in unichain MDPs where the optimal bias is unique, the bias can be estimated to error $\varepsilon$ in $\widetilde{O}(SA(1+\Dstar)^3 \varepsilon^{-2})$ samples.

Our algorithm \Algname{} uses a reference solution to compute a reshaped reward, which as we discuss in Section \ref{sec:proof-sketch} is equivalent to common reference-based variance reduction \citep{wainwright_variancereduced_2019, li_sample_2022}. This reshaped reward conveniently enables reuse of the SAVIA+ algorithm \citep{lee_nearoptimal_2025} as a subroutine, which is a model-free algorithm for minimizing the Bellman fixed-point residual based on stochastic Halpern iteration that itself uses recursive variance reduction.
Our Proposition \ref{prop:saviaplus-approximate} refines and generalizes the analysis of SAVIA+ and may be of independent interest. 

We believe this Bellman sharpness property, and our analysis of it under many different well-studied classes of MDPs, is of wide interest and applicability.
As one application, we show that Bellman sharpness implies geometric convergence rates with exact Bellman evaluations for two fixed-point iterations, namely relaxed (Krasnosel'ski\u{\i}-Mann) value iteration and a restarted Halpern iteration, converging to fixed-point residual below $\eta$ in $O(\Kerr^2 \log \max\{e, R_0/\eta\})$ and $O(\Kerr \log \max\{e, R_0/\eta\})$ iterations, respectively, where $R_0 = \spannorm{\Qop q_0 - q_0}$ is an initial residual bound.

\section{Related work}

\begin{table}
\renewcommand{\arraystretch}{1.4} 
\centering
\begin{tabular}{llc}
\toprule
Reference & Complexity  & Prior knowledge \\ \midrule
\citet{jin_efficiently_2020} & $SA \tunif^{2} \varepsilon^{-2}$  & Run \\
\citet{li_stochastic_2024a} & $SA \tunif^{3} \varepsilon^{-2}$  & Run \\
\citet{zhang_sharper_2023a} & $SA H^{2} \varepsilon^{-2} + S^{2} A H \varepsilon^{-1}$ & Run \\
\citet{jin_feasible_2024} & $SA \tunif^{8} \varepsilon^{-8}$ & Budget \\
\citet{bravo_stochastic_2026} & $SA H^{7} \varepsilon^{-7}$  & Budget \\
\citet{jiao_sample_2026} & $SAH^5 \varepsilon^{-5}$ & Budget \\
\citet{lee_nearoptimal_2025} & $SA H^2 \varepsilon^{-2}$ & None \\
\textbf{Theorem \ref{thm:main}} & $SA[H\varepsilon^{-2} + \Kerr^2 \varepsilon^{-1}]$ & None \\
\textbf{Corollary \ref{cor:main-unichain}} & $SA[H\varepsilon^{-2} + \tunif^2 \varepsilon^{-1}]$ & None
  \\ \midrule
\cite{jin_tight_2021} & $\Omega(SA\tunif \varepsilon^{-2})$ & Lower bound  \\
\bottomrule
\end{tabular}
\caption{\textbf{Model-free sample complexities for solving average-reward MDPs} to suboptimality $\varepsilon$. Here $H = \spannorm{h^\star}$; all bounds involving $H$ assume $H \geq 1$ and hold for weakly communicating MDPs. Bounds using the uniform mixing time $\tunif$ further assume a uniformly mixing MDP. We always have $H \leq O(\tunif)$. All bounds ignore logarithmic factors. Run, Budget, and None mean that prior knowledge of complexity parameters is needed to run the algorithm, is needed to set the budget to achieve $\varepsilon$ suboptimality, or is not needed, respectively.
}
\label{table:model-free}
\end{table}

\paragraph{Model-free average-reward policy learning}
Table \ref{table:model-free} compares prior model-free algorithms for solving average-reward MDPs, focusing on guarantees for weakly communicating or uniformly mixing MDPs in terms of the complexity parameters $\spannorm{h^\star}$ or $\tunif$, respectively. Two notable works not included are \citet{wang_primaldual_2017}, which depends on the mixing time as well as a certain ergodicity measure, and \citet{neu_dealing_2024}, which was among the first approaches to remove the need for prior parameter knowledge, but has an output-policy-dependent guarantee less directly comparable to the bounds in the table.
Since $H \leq O(\tunif)$ \citep{wang_sampleoptimal_2022, zurek_plugin_2025}, the lower bound of \citet{jin_tight_2021} implies a $\Omega(SA H \varepsilon^{-2})$ lower bound when $H \geq 1$. Their lower bound applies to nonadaptive sampling whereas our Algorithm \ref{alg:main} \Algname{} samples adaptively. As discussed in Subsection \ref{sec:main-algorithm} we believe it would be straightforward to modify \Algname{} for the nonadaptive sampling setting. \citet{wang_sampleoptimal_2022} show a $\Omega(SA H \varepsilon^{-2}\log(1/\delta))$ lower bound which holds under adaptive sampling, and \citet{zurek_bellman_2026} give an improved logarithmic dependence of $\Omega(SA H \varepsilon^{-2}\log(SA/\delta))$ for nonadaptive sampling, which notably is matched by the leading term of our Theorem \ref{thm:main}.

\paragraph{Model-based average-reward sample complexity}
The best-studied model-based approach for average-reward RL is the discounted plug-in approach
\citep{jin_tight_2021, wang_sampleoptimal_2022}.
This was shown to be minimax-optimal for the mixing-based class by \citet{wang_optimal_2024} and more strongly for the span-based weakly communicating class by \citet{zurek_spanbased_2024}, who also consider general (non-weakly-communicating) MDPs.
This approach requires prior knowledge of the complexity parameter to set the discount factor. 
\citet{tuynman_finding_2024} address this by setting the discount factor with a diameter estimate.
\citet{zurek_spanagnostic_2025a} develop penalization approaches which achieve the minimax-optimal $\widetilde{O}(SA\spannorm{h^\star}\varepsilon^{-2})$ rate without prior knowledge.

\paragraph{Model-free discounted sample complexity}
Many developments in the use of variance reduction for model-free RL were first made in the discounted setting.
\citet{wainwright_variancereduced_2019} uses an SVRG-inspired \citep{johnson_accelerating_2013} modification of Q-learning to achieve the optimal complexity for estimating the discounted value function \citep{azar_minimax_2013}; this algorithm is the closest inspiration for our approach.
\citet{li_sample_2022} extends this technique to the asynchronous setting.
\citet{sidford_nearoptimal_2018,sidford_variance_2023} further make modifications to ensure monotone updates and more strongly achieve the optimal rate for discounted policy optimization.
\citet{jin_truncated_2024} uses a different recursive variance reduction scheme \citep{nguyen_sarah_2017} to further improve sample efficiency.

\paragraph{Planning with exact Bellman evaluations}
\citet{schweitzer_asymptotic_1977} characterize the asymptotic period of the Picard value iteration iterates and when they converge in the ordinary sense.
\citet{white_dynamic_1963} first shows that the value iteration iterates are geometrically convergent after normalizing by subtracting a reference state, under a certain condition.
\citet{federgruen_contraction_1978} give many further sufficient and necessary conditions for the undiscounted Bellman operator to be a multistep span contraction. As discussed in Subsection \ref{sec:multistep_analyses} these imply bounds on the Bellman sharpness conditioning.
Contrasting these global contraction guarantees, several works establish local geometric convergence of the Picard iterates.
\cite{morton_discounting_1977} show local geometric convergence in terms of spectral properties under uniqueness and ergodicity assumptions.
\citet{schweitzer_geometric_1979} shows that whenever value iteration converges the asymptotic convergence is geometric, even in multichain MDPs.
\citet{lee_optimal_2025} and \citet{zurek_faster_2025} give nonasymptotic convergence bounds for general MDPs.

\paragraph{Bellman sharpness and error bounds}
Abstract versions of our Bellman sharpness property have been considered under various names. Our name is specifically inspired by the fact that it is the weak-sharp-minima property of the span of the Bellman residual \citep{burke_weak_1993}.
It is also a form of (global) metric subregularity \citep{dontchev_implicit_2014} or linear regularity \citep{bauschke_linear_2015}.
To the best of our knowledge this property has not appeared in the context of the Bellman operator, with the very recent exception of the work \citet{kar_o1_2026} that was published during the final preparation of this manuscript. Hence all of our results were developed independently.
Our only overlapping result is the finiteness of $\Kerr$ in weakly communicating MDPs, Proposition \ref{prop:global-error-bound}; our quantitative bounds (see Proposition~\ref{prop:global-error-bound_quantitative}) are different but also depend on the inverse of the gap between the optimal and largest suboptimal gains.
\citet{kar_o1_2026} study the convergence of Q-learning in a gap-dependent regime which also depends on this inverse gap separately from the dependence through Bellman sharpness. In contrast, we identify many settings where the Bellman sharpness is bounded independently from this gap and our algorithm adapts to the Bellman sharpness conditioning $\Kerr$ in a black-box manner.
Our bound on Bellman sharpness for unichain MDPs is connected to the theory of Markov chain group inverses \citep{meyerjr._role_1975}. The characterization of Bellman equation solutions of \citet{schweitzer_functional_1978} is used in our proof of the finiteness of $\Kerr$ in weakly communicating MDPs.
\citet{hoffman_approximate_1952} give a classical bound on solution distance in terms of residual for linear inequalities. Such bounds are useful in optimization for convergence analyses \citep{luo_error_1993}, and have been exploited through restarting for many problems such as accelerated convex optimization \citep{roulet_sharpness_2020} and first-order methods for linear programming \citep{applegate_faster_2023, lu_restarted_2024}.

\section{Problem setting}\label{sec:setting}

\paragraph{MDPs and Markov chains}
Let $\S$ and $\A$ be finite state and action spaces, respectively, of sizes $S = |\S|$ and $A =|\A|$. For any finite set $X$ we let $\Delta(X)$ denote the probability simplex over $X$. Let $P : \S \times \A \to \Delta(\S)$ be the transition kernel and $r : \S \times \A \to [0,1]$ be the true reward function. We also commonly treat $P$ as an $SA \times S$ row-stochastic matrix and $r$ as a vector in $\R^{SA}$.
The true MDP is the tuple $(\S, \A, P, r)$.
Let $\PiSD$ and $\PiSR$ be the sets of stationary deterministic and stationary randomized policies, which are the sets of functions $\S \to \A$ and $\S \to \Delta(\A)$, respectively.

Given a starting state $s \in \S$, a policy $\pi \in \PiSR$ induces a Markov chain over $\S \times \A$ by $S_0 = s, A_t \sim \pi(\cdot \mid S_t), S_{t+1} \sim P(\cdot \mid S_t, A_t)$, and we write $\E^\pi_s$ for the corresponding expectation.
The transition matrix of this state-action chain induced by $\pi$ is $P^\pi \in \R^{SA \times SA}$ where $P^\pi_{sa,s'a'} = P(s' \mid s, a) \pi(a' \mid s')$. The trajectory over states $(S_0, S_1, \dots)$ is also a Markov chain over $\S$ and it has transition matrix $P_\pi \in \R^{S \times S}$ where $(P_\pi)_{s,s'}= \sum_a \pi(a \mid s) P(s' \mid s,a)$.
We define the state and state-action limiting matrices $\Pinf_{\pi} \in \R^{S\times S}, \Pinf^{\pi} \in \R^{SA \times SA}$ and the deviation matrix $D_\pi \in \R^{S \times S}$ \citep[Appendix A]{puterman_markov_1994} by
\begin{equation}
 \Pinf_{\pi} = \lim_{T \to \infty}\frac{1}{T}\sum_{t = 0}^{T - 1}P_{\pi}^{t}, \quad \Pinf^{\pi} = \lim_{T \to \infty}\frac{1}{T}\sum_{t = 0}^{T - 1}(P^{\pi})^{t}, \quad
 D_{\pi} = (I - P_{\pi} + \Pinf_{\pi})^{-1} - \Pinf_{\pi}.
 \label{eq:deviation-definition}
\end{equation}
We note that $D_{\pi}$ is well-defined in any finite MDP, including for periodic or multichain policies $\pi$. See Appendix \ref{app:identities} for key properties of $D_\pi$.

\paragraph{Notation}
We generally refer to functions $\S \to \R$ and $\S \times \A \to \R$ as state functions and state-action functions, respectively, and also interchangeably treat them as vectors in $\R^S$ and $\R^{S A}$.
For a state or state-action function $x$, define the span seminorm $\spannorm{x} = \max_{i} x(i) - \min_{i} x(i)$, the infinity norm $\infnorm{x} = \max_i |x(i)|$, the one norm $\onenorm{x} = \sum_i |x(i)|$, the total variation norm $\tvnorm{x} = \frac{1}{2}\onenorm{x}$, and the infinity-to-infinity operator norm $\infinfnorm{M} = \max_i \onenorm{M_i^\top}$ where $M_i$ is the $i$th row of $M$. We use $\circ$ to denote elementwise products of vectors and $x^{\circ 2}$ to denote the elementwise square of $x$.
For any state function $v$ define $\Var_{P_{sa}}(v) = P_{sa} v^{\circ 2} - (P_{sa} v)^{2}$, and also the vectorized version $\Var_{P}(v) \in \R^{\S \times \A}$ where $\Var_{P}(v) (s,a) = \Var_{P_{sa}}(v)$.
The vectors $\one$ and $\zero$ have all entries equal to one and zero, respectively, with dimension determined by their context.
Let $\delta_s \in \R^S$ denote the standard basis vector $\delta_s(s') = \ind(s' = s)$.
Universal constants denoted by $C$ may change from line to line.
Throughout, $O(SA)$ space means $O(SA)$ scalar machine words (i.e. we do not consider bit complexity).

We now define more vectorized notation. Define the lifting operator $\ext : \R^{\S} \to \R^{\S \times \A}$, maximization operator $\Mop : \R^{\S \times \A} \to \R^{\S}$, and policy operator $\Pi_{\pi} : \R^{\S \times \A} \to \R^{\S}$ by
\begin{equation*}
 (\ext v)(s,a) = v(s), \qquad
 (\Mop q)(s) = \max_{a} q(s,a), \qquad
 (\Pi_{\pi} q)(s) = \sum_{a} \pi(a \mid s)q(s,a).
\end{equation*}
Note that $\ext, \Pi_\pi$ are linear and we also treat them as matrices.
Then $P_{\pi} = \Pi_{\pi} P$, $f_{\pi} = \Pi_{\pi} f$, and $P^{\pi} = P \Pi_{\pi}$.
Also the operators $P$, $\Pi_{\pi}$, and $\Mop$ are span nonexpansive, $\spannorm{\ext v} = \spannorm{v}$, and $\Pi_{\pi} \ext = I$, where $I$ is the identity matrix.
For any $q \in \R^{\S \times \A}$ we define the greedy policy $\pi_{q} \in \PiSD$ with respect to $q$ by $\pi_{q}(s) \in \argmax_{a} q(s,a)$ (breaking ties in some arbitrary fixed deterministic way).
Inequalities between vectors are interpreted componentwise.

\paragraph{Average-reward MDPs}
For a reward function $f : \S \times \A \to \R$ and a policy $\pi \in \PiSR$, we write $f_{\pi}(s) = \sum_{a} \pi(a \mid s) f(s, a)$. The average reward (or gain) of $\pi$ for reward $f$ is
\begin{equation}
 \rho_{f}^{\pi}(s) = \lim_{T \to \infty} \frac{1}{T}
 \E_{s}^{\pi} \sum_{t = 0}^{T - 1} f(S_{t}, A_{t}) = \lim_{T \to \infty} \frac{1}{T}
 \E_{s}^{\pi} \sum_{t = 0}^{T - 1} f_\pi(S_{t}) = \delta_s^\top \Pinf_\pi f_\pi.
 \label{eq:gain-definition}
\end{equation}
Define the optimal gain by $\rho_{f}^{\star}(s) = \max_{\pi \in \PiSD}\rho_{f}^{\pi}(s)$.
We always regard $\rho_{f}^{\pi}$ and $\rho_{f}^{\star}$ as state vectors in $\R^{\S}$, even when they are constant across states.
Define the state and state-action Bellman operators $\Top_f : \R^{\S} \to \R^\S$, $\Qop_f : \R^{\S \times \A} \to \R^{\S \times \A}$ by
\begin{equation*}
 (\Top_{f} v)(s) = \max_{a}\{f(s, a) + P_{sa} v\}, \qquad
 (\Qop_{f} q)(s, a) = f(s, a) + P_{sa} \max_{b} q(\cdot, b).
\end{equation*}
Equivalently, in the vectorized notation we have $\Top_{f} v = \Mop(f + Pv), \Qop_{f} q = f + P \Mop q$.
For the original reward function $r$ we abbreviate $\Top = \Top_{r}$ and $\Qop = \Qop_{r}$.
We remark that we provide these definitions for arbitrary rewards because our main algorithm replaces $r$ with a certain reshaped reward.

The MDP is \emph{weakly communicating} if 1) there is a nonempty set $\mathcal{C} \subseteq \S$ such that for all $s, s' \in \mathcal{C}$, there exists some $\pi \in \PiSR$ such that $s'$ is reachable from $s$ in the Markov chain $P_\pi$, and 2) all states in $\S \setminus \mathcal{C}$ are transient under all $\pi \in \PiSR$.
In a finite weakly communicating MDP, $\rho_{f}^{\star}$ is constant across states, there exists some $\pi^\star \in \PiSD$ such that $\rho_{f}^\star = \rho^{\pi^\star}_{f}$, and also there exists some $h_{f}^{\star} : \S \to \R$ such that
\begin{equation*}
 \rho_{f}^{\star} + h_{f}^{\star} = \Top_{f}h_{f}^{\star}.
\end{equation*}
See \citet[Chapters 8-9]{puterman_markov_1994}. We refer to any such Bellman equation solution $h_{f}^{\star}$ as an optimal bias. (This is sometimes referred to as a Bellman-optimal bias.)
Given such a bias, we define the corresponding optimal action bias $q_{f}^{\star} : \S \times \A \to \R$ (sometimes referred to as a differential Q-function) by
\begin{equation}
 q_{f}^{\star} = f - \ext\rho_{f}^{\star} + Ph_{f}^{\star}, \label{eq:original-action-bias}
\end{equation}
and then we have
\begin{equation*}
 \Mop q_{f}^{\star} = h_{f}^{\star} \qquad \text{and} \qquad
 \Qop_{f}q_{f}^{\star} = q_{f}^{\star} + \ext\rho_{f}^{\star}.
\end{equation*}
Fix an optimal bias $h^{\star}$ for the original reward $r$, write $q^{\star}$ for its corresponding action bias, and set $H = \spannorm{h^{\star}}$ and $B = H + 1$. Note that since $r \in [0,1]^{SA}$, $\spannorm{q^{\star}} \leq \spannorm{r} + \spannorm{h^{\star}} \leq B$.
For span-based sample-complexity comparisons, we consider the standard regime $H \geq 1$, in which $H \leq B \leq 2H$. Our bounds stated in terms of $B$ are still valid for all $H \geq 0$.

The MDP is \emph{unichain} if for every stationary randomized policy $\pi \in \PiSR$, the Markov chain $P_\pi$ is unichain, meaning that $P_\pi$ contains exactly one recurrent class, possibly with additional transient states. In this case we also say that the transition kernel $P$ is unichain.
All unichain MDPs are weakly communicating \citep{puterman_markov_1994}.
In a unichain MDP, the optimal bias and optimal action bias are unique up to an additive shift by a multiple of $\one$ \citep{puterman_markov_1994}.

\paragraph{Generative model}
We assume that the transition kernel $P$ is unknown but we have access to a generative model \citep{kearns_finitesample_1998}, which returns for each query at $(s, a)$ an independent next state $S'\sim P_{sa} = P(\cdot \mid s, a)$. We assume that the reward function $r$ is known.

\section{Bellman sharpness}\label{sec:global-error-bound}
In this section we introduce the central Bellman sharpness property and discuss its specialization to the unichain and uniformly mixing settings.
For the original reward $r$, we define the Bellman solution set $\Sol_{r}$ and the span distance to it $\dist( \cdot, \Sol_{r})$ by
\begin{equation*}
 \Sol_{r} = \{z \in \R^{SA}: \spannorm{\Qop z - z} = 0\},
 \qquad \dist(q, \Sol_{r}) = \inf_{z \in \Sol_{r}} \spannorm{q - z}.
\end{equation*}
Every $z \in \Sol_{r}$ satisfies $\Qop z = z + \ext \rho_{r}^{\star}$ \citep[Chapter 9]{puterman_markov_1994}. The solution set $\Sol_{r}$ is always nonempty in weakly communicating MDPs, and by Lemma~\ref{lem:solution-distance-attainment} the above infimum is attained.
\begin{definition}[Bellman sharpness]
    \label{def:bellman-sharpness}
    Suppose that the MDP $(\S, \A, P, r)$ has nonempty Bellman solution set $\Sol_{r}$.
    We define the \emph{Bellman condition number} $\Kerr$ as the smallest constant in $[1,\infty]$ such that, for all $q \in \R^{SA}$, we have
    \begin{equation}
     \dist(q, \Sol_{r}) \leq \Kerr\spannorm{\Qop q - q}.
     \label{eq:global-error-bound}
    \end{equation}
    We say that the MDP satisfies \emph{Bellman sharpness} if $\Kerr < \infty$.
\end{definition}
We call condition~\eqref{eq:global-error-bound} Bellman sharpness because (when $\Kerr < \infty$) it can equivalently be written $\spannorm{\Qop q - q} \geq \frac{1}{\Kerr} \dist(q, \Sol_{r})$, yielding linear growth of the Bellman span residual away from its zero set $\Sol_r$. We emphasize that this does not require a unique optimal bias solution, but rather concerns distance from the solution set.
The following proposition establishes Bellman sharpness (finiteness of $\Kerr$) for all finite weakly communicating MDPs. Also, it shows we can further bound every optimal action-bias span in terms of $\Kerr$.

\begin{proposition}\label{prop:global-error-bound}
If the MDP $(\S, \A, P, r)$ is weakly communicating, then the Bellman condition number $\Kerr$ in~\eqref{eq:global-error-bound} is finite.
\end{proposition}
The proof is in Appendix~\ref{app:global-error-bound}, and follows from Proposition~\ref{prop:global-error-bound_quantitative} which further provides a quantitative bound. While this quantitative bound has a dependence on the smallest suboptimality of a gain-suboptimal policy, and thus is not bounded in terms of the bias span or a time-based parameter, we show in Appendix \ref{app:irreducible_sharpness} that in the case that there exists some irreducible gain-optimal policy, then $\Kerr$ can be bounded in terms of a hitting time of that policy; see Lemma \ref{lem:irreducible_sharpness} for details.
Also, contrasting the result in the next subsection, we emphasize this concerns only the original reward $r$, meaning that the conditioning $\Kerr$ is reward-dependent.
By Lemma \ref{lem:solution-span-bound} we also have that $\spannorm{h^\star} \leq \spannorm{q^\star} \leq \Kerr$ in weakly communicating MDPs.

\subsection{Unichain specialization}\label{sec:deviation-parameter}

For any $\pi \in \PiSR$, let $D_{\pi}$ be its deviation matrix from~\eqref{eq:deviation-definition}.
The deviation matrix $D_{\pi}$ can equivalently be defined as the Drazin or group inverse of $(I - P_\pi)$, and it plays a fundamental role in the theory of average-reward MDPs and Markov chains more broadly \citep{puterman_markov_1994, meyerjr._role_1975, meyerjr._condition_1980, meyer_sensitivity_1994}.
We define the \emph{uniform deviation parameter}
\begin{equation}
 \Dstar = \sup_{\pi \in \PiSR} \infinfnorm{D_{\pi}}.
 \label{eq:deviation-parameter}
\end{equation}
For a unichain MDP, $\max_{\pi \in \PiSD} \infinfnorm{D_{\pi}} \leq \Dstar \leq 2 \max_{\pi \in \PiSD} \infinfnorm{D_{\pi}}$, so restricting the supremum to deterministic policies changes it by at most a factor of two (see Lemma~\ref{lem:deterministic-deviation} in Appendix~\ref{app:deterministic-deviation}), and also implies the finiteness of $\Dstar$ in unichain MDPs (since there are a finite number of deterministic policies).
We also let $\Kdev = 1 + \Dstar$, which is more convenient for stating our guarantees since the added one accounts for passing from state functions to state-action functions and also ensures that $\Kdev \geq 1$.

The reason for defining the uniform deviation parameter is that in unichain MDPs it upper-bounds the Bellman conditioning.
\begin{lemma}\label{lem:stability}
If $P$ is unichain, then for any reward function $f \in \R^{SA}$ and for all $q \in \R^{SA}$, we have
\begin{equation}
 \tspannorm{q - q_{f}^{\star}} \leq \Kdev \tspannorm{\Qop_{f} q - q}.
 \label{eq:residual-stability}
\end{equation}
\end{lemma}
In unichain MDPs the optimal action-bias $q_{f}^{\star}$ is unique (modulo shifts), so the solution set distance reduces to $\tspannorm{q - q_{f}^{\star}}$.
Notably this Bellman condition number bound does not depend on the reward function, so it holds uniformly over all reward functions for the MDP.
The bound also is unaffected by the existence of periodic policies.
Lemma \ref{lem:stability} is proven in Appendix~\ref{app:poisson}.

\subsection{Uniform mixing specialization}

A very commonly used complexity parameter for unichain MDPs (e.g. \citealt{jin_efficiently_2020,li_stochastic_2024a}) is the uniform mixing time.
If $P_{\pi}$ is unichain, let $d_{\pi} \in \R^{1 \times S}$ be its unique stationary distribution (which has $d_{\pi}(s) = 0$ for transient $s$). We treat $d_\pi$ as a row vector. Note that $\Pinf_\pi = \one d_{\pi}$.
We define the mixing and uniform mixing times
\begin{equation}
 t_{\mathrm{mix}}(\pi) = \inf \left\{t \in \N:
 \max_{s \in \S} \tvnorm{P_{\pi}^{t}(s, \cdot) - d_{\pi}} \leq \tfrac{1}{4}\right\} \qquad \text{and} \qquad \tunif = \sup_{\pi \in \PiSR} t_{\mathrm{mix}}(\pi).
 \label{eq:mixing-time-definition}
\end{equation}
This definition uses the supremum over randomized policies; some works instead restrict to only deterministic policies (e.g. \citealt{jin_tight_2021,wang_optimal_2024}), although our convention is also common (e.g. \citealt{jin_efficiently_2020,li_stochastic_2024a}).
We adopt the standard definition that $\inf \emptyset = \infty$, so $t_{\mathrm{mix}}(\pi)$ and thus also $\tunif$ can be $\infty$ if $\pi$ is periodic, while $\Dstar$ is always finite in unichain MDPs.
Moreover, we can show that $\Dstar$ is always smaller than $\tunif$ up to a constant.
\begin{lemma}\label{lem:mixing-deviation}
For every unichain policy $\pi \in \PiSR$, we have
\begin{equation}
 \infinfnorm{D_{\pi}} \leq 3 t_{\mathrm{mix}}(\pi).
 \label{eq:mixing-deviation-bound}
\end{equation}
Consequently $\Dstar \leq 3 \tunif$ and $\Kdev \leq 1 + 3 \tunif \leq 4 \tunif$.
\end{lemma}
See Appendix~\ref{app:mixing-comparison} for this standard bound. 
Combining with Lemma \ref{lem:solution-span-bound} and Lemma~\ref{lem:stability} gives $H \leq \Kerr \leq \Kdev \leq 4 \tunif$, that is, the optimal bias span is bounded by the Bellman condition number, which in turn is bounded in unichain MDPs by the uniform deviation parameter, and in mixing MDPs the uniform deviation can further be bounded in terms of the uniform mixing time.

\section{Bellman sharpness with exact Bellman evaluations}\label{sec:exact-main}
To help understand the implications of the Bellman sharpness condition and its relationship with previous conditions, and also as a warm-up to our main results, we first present some convergence guarantees based on sharpness for solving average-reward MDPs with exact Bellman evaluations.
First, we show that Bellman sharpness implies a geometric convergence rate for relaxed value iteration---Krasnosel'ski\u{\i}-Mann applied to the Bellman operator---in terms of the Bellman conditioning $\Kerr$.

\begin{theorem}
\label{thm:relaxed-value-iteration}
Suppose the MDP $(\S, \A, P, r)$ is weakly communicating. For arbitrary initialization $q_{0} \in \R^{SA}$, define the sequence $(q_k)_{k \geq 0}$ by
\begin{equation}
    q_{k+1} = \frac{1}{2}\bigl(q_{k} + \Qop q_{k}\bigr). \label{eq:relaxed-value-iteration_update}
\end{equation}
Then there is a universal constant $C > 0$ such that, for any $q_0$ and all $k \geq 0$,
\begin{equation*}
    \spannorm{\Qop q_k - q_k} \leq 2 \exp \left( -\frac{Ck}{\Kerr^2} \right) \spannorm{\Qop q_0 - q_0}.
\end{equation*}
\end{theorem}
The proof is in Appendix~\ref{app:exact-halpern} and follows immediately from combining the Krasnosel'ski\u{\i}-Mann convergence analysis of \citet[Theorem 1]{cominetti_rate_2014}, which yields $\spannorm{\Qop q_k - q_k} \leq O \big(\frac{\spannorm{q_0 - q^\star}}{\sqrt{k}} \big)$, with Bellman sharpness.
Equivalently,
\[O\left(\Kerr^2 \log \max\{e, \spannorm{\Qop q_0 - q_0}/\eta\} \right)\]
iterations suffice to produce an iterate with residual less than $\eta$.

By using adaptive restarting, the quadratic dependence on the Bellman conditioning $\Kerr$ can be improved to linear.
This residual-based restarting principle is known in more general contexts, see \citet[Theorem 15]{diakonikolas_halpern_2020} and  \citet[Section 3.3]{diakonikolas_pushing_2026}.
For the base iteration, we use Halpern's iteration with anchor weight $2/(k + 2)$.
At every iteration, we check the span residual and continue the current Halpern trajectory until the residual halves, at which point we reset the anchor to the current point and also reset the iteration counter. The full procedure is provided as Algorithm~\ref{alg:restarted-halpern}. 

\begin{theorem}\label{thm:restarted-halpern}
Suppose the MDP $(\S, \A, P, r)$ is weakly communicating. For a universal constant $C > 0$, for arbitrary initialization $q_{0} \in \R^{SA}$, Algorithm~\ref{alg:restarted-halpern} generates a sequence $(q_k)_{k \geq 0}$ of iterates satisfying, for all $k\geq 0$,
\begin{equation*}
    \spannorm{\Qop q_k - q_k} \leq 2 \exp\left(- \frac{Ck}{\Kerr} \right)\spannorm{\Qop q_0 - q_0}.
\end{equation*}
\end{theorem}

Consequently
\[O\left(\Kerr \log \max\{e, \spannorm{\Qop q_0 - q_0}/\eta\} \right)\]
iterations suffice to produce an iterate with residual less than $\eta$.
The proof is provided in Appendix~\ref{app:exact-halpern}, and it simply combines existing Halpern convergence analyses (e.g. \citealt{lee_optimal_2025, contreras_optimal_2023}) with the Bellman sharpness condition. Algorithm~\ref{alg:restarted-halpern} also does not need to know $\Kerr$. Like the previous theorem, Proposition~\ref{prop:global-error-bound} makes this guarantee applicable to any fixed finite weakly communicating MDP. 
We also briefly remark that while the above theorems state geometric convergence guarantees for the Bellman residual, they immediately yield bounds on the distance from the solution set and policy suboptimality:
If $\spannorm{\Qop q - q} \leq \eta$, then by Bellman sharpness $\dist(q, \Sol_r) \leq \Kerr \eta$, and by standard arguments (e.g. Lemma~\ref{lem:certificate} or \citealt{puterman_markov_1994}) the greedy policy $\pi_q$ with respect to $q$ satisfies $\rho^{\pi_q} \geq \rho^\star - \eta \one$.
Therefore in the unichain specialization that $\Sol_r$ comprises constant shifts of a single optimal action-bias $q^\star$, these results also give geometric convergence rates for computing $q^\star$ (and consequently $h^\star$).

Now we discuss how these linear convergence rates are compatible with the worst-case $\Omega(1/k)$ Bellman-error lower bound shown by \citet[Theorem 3]{lee_optimal_2025} for methods satisfying a iterate-linear-span condition. Their construction requires the MDP instance to depend on the number of iterations $k$, and in particular the number of states in their instances grows linearly with $k$.
Our guarantees depend additionally on the Bellman conditioning $\Kerr$, and this grows linearly with the number of states in their instances, and thus is unbounded over the entire infinite family.
Thus Theorems \ref{thm:relaxed-value-iteration} and \ref{thm:restarted-halpern} do not imply a uniform geometric rate over all weakly communicating MDPs subject to a certain initial bias distance, but rather yield instance-specific linear convergence.
However, as a consequence of Lemmas \ref{lem:stability} and \ref{lem:mixing-deviation}, these theorems do yield linear convergence uniformly over MDPs with a prescribed bound on their uniform deviation parameter $\Dstar$ or their uniform mixing time $\tunif$, which are new findings to the best of our knowledge.

\subsection{Relationship to multistep contraction analyses}
\label{sec:multistep_analyses}

Now we discuss the relationship between these theorems and classical nonasymptotic convergence analyses in undiscounted settings.
Many classical analyses are phrased in terms of the state Bellman operator $\Top$, so for comparison we also define a value-function-based Bellman sharpness condition.
\begin{definition}[Value Bellman sharpness]
    \label{def:value-bellman-sharpness}
    Let $\mathcal{H}_r = \{h \in \R^S: \spannorm{\Top h - h} = 0\}$ be the Bellman value solution set.
    Suppose that $\mathcal{H}_r$ is nonempty for the MDP $(\S, \A, P, r)$.
    We define the \emph{value Bellman condition number} $\Kerr_V$ as the smallest constant in $[1,\infty]$ such that, for all $v \in \R^{S}$, we have
    \begin{equation}
     \inf_{h \in \mathcal{H}_r} \spannorm{v - h} \leq \Kerr_V \spannorm{\Top v - v}.
     \label{eq:value-bellman-sharpness-bound}
    \end{equation}
\end{definition}
By Lemma \ref{lem:value-state-action-sharpness-equiv} we have $\Kerr_V \leq \Kerr \leq \Kerr_V+1$, so in particular Bellman sharpness is equivalent to finiteness of $\Kerr_V$.
Many classical convergence conditions are sufficient conditions for the convergence of Picard iteration (repeated application of $\Top$), and can be subsumed by the following multistep contraction property \cite[Theorem 8.5.3]{puterman_markov_1994}, \citep{federgruen_contraction_1978}:
We say $\Top$ is a $(K, \alpha)$-multistep span contraction if there exists an integer $K \geq 1$ and $\alpha \in [0, 1)$ such that, for any $v,v' \in \R^S$,
\begin{equation}
    \spannorm{{\Top}^K v - {\Top}^K v'} \leq \alpha \spannorm{v - v'}. \label{eq:K-step-contraction}
\end{equation}
This property~\eqref{eq:K-step-contraction} can easily be seen to imply convergence to a Bellman residual less than $\eta$ in $O(\frac{K}{1-\alpha}\log \max\{e, \spannorm{\Top v_0 - v_0}/\eta\} )$ Picard iterations (from initialization $v_0 \in \R^S$).
As we show by a simple telescoping argument in Lemma \ref{lem:multistep-span-contraction-sharpness-bound}, $(K, \alpha)$-multistep span contractivity also implies that $\Kerr_V \leq \frac{K}{1-\alpha}$, so (since $\Kerr \leq \Kerr_V + 1$ by Lemma \ref{lem:value-state-action-sharpness-equiv}) restarted Halpern iteration converges (at least) as fast by Theorem \ref{thm:restarted-halpern}.
Therefore Bellman sharpness gives a more general sufficient condition for geometric convergence, and the many settings satisfying multistep span contraction also provide Bellman sharpness bounds.
This observation also immediately yields corollaries of the next section's sample complexity results in terms of multistep span contractivity.

One common sufficient condition is the following: if $P$ is unichain and there exists $p_0 > 0$ such that $P(s \mid s, a) \geq p_0$ for all $s,a$, then $\Top$ is a multistep span contraction
\citep{federgruen_contraction_1978,puterman_markov_1994}.
A way to ensure this self-transition property holds and furthermore preserve the gains of all policies is to apply the Schweitzer aperiodicity transformation \citep{schweitzer_iterative_1971}, wherein we
define the lazy transformed kernel $\widetilde{P}(s' \mid s, a) = \frac{1}{2} \ind(s' = s) + \frac{1}{2}P(s' \mid s, a)$ and reward $\widetilde{r} = \frac{1}{2}r$. Letting $\widetilde{\Top}$ denote the state Bellman operator of the transformed MDP, we observe that Picard iteration of $\widetilde{\Top}$ is identical to Krasnosel'ski\u{\i}-Mann iteration of the original Bellman operator $\Top$. Therefore geometric convergence of the iteration~\eqref{eq:relaxed-value-iteration_update} is well-known in unichain MDPs, although we still find it surprising that our sharpness-based analysis generalizes and simplifies this classical fact. 

\section{Model-free sample complexity}
Now we present our main theorem on the sample complexity of a model-free algorithm for solving MDPs. 
We defer the statement of Algorithm \ref{alg:main} to Section \ref{sec:algorithm}.

\begin{theorem}\label{thm:main}
Suppose the MDP is weakly communicating. Fix $\varepsilon \in (0,1]$, $\delta \in (0,1)$, an optimal bias $h^{\star}$, and let $\Kerr$ be the Bellman condition number. Set $B = 1 + \spannorm{h^{\star}}$ and
$\lgf = 1 + \log\!\left(\frac{SA\Kerr}{\varepsilon\delta}\right)$.
Algorithm~\ref{alg:main} terminates almost surely and uses $O(SA)$ space.
There is a universal constant $C$ such that with probability at least $1 - \delta$, its returned policy $\pihat$ satisfies
\begin{equation*}
    \rho_{r}^{\star} - \rho_{r}^{\pihat} \leq \varepsilon \one,
\end{equation*}
and its total number of used transition samples $N_{\mathrm{tot}}$ satisfies
\begin{equation}
 N_{\mathrm{tot}} \leq CSA\left[
 \frac{B}{\varepsilon^{2}}\log\!\left(\frac{eSA}{\delta}\right)
 + \frac{\Kerr^{2}}{\varepsilon}\lgf^{5}\right].
 \label{eq:main-samples}
\end{equation}
\end{theorem}
For each fixed instance, the second Bellman-conditioning-dependent term is lower order as $\varepsilon$ decreases. Up to logarithmic factors, the leading bound is $SA B\varepsilon^{-2}$ when $\varepsilon \lesssim B/\Kerr^{2}$, and in the standard regime $H \geq 1$, this then matches the span-based minimax rate \citep{wang_sampleoptimal_2022,zurek_spanbased_2024}. 
We note that the Bellman condition number $\Kerr$ is not generally bounded in terms of $B$, so this is an instance-dependent guarantee rather than a minimax complexity bound over the class of MDPs with a prescribed bias span.
We also emphasize that Algorithm~\ref{alg:main} requires no knowledge of $B$ or $\Kerr$, so in particular it is adaptive to instances where these quantities happen to be small.

Next we present our corollary for unichain MDPs---which furthermore can be specialized to uniformly mixing MDPs---where the Bellman condition number can be bounded in a reward-independent way, yielding instance-uniform minimax bounds.
\begin{corollary}\label{cor:main-unichain}
In a unichain MDP, the sample bound in Theorem~\ref{thm:main} simplifies to
\begin{equation}
 N_{\mathrm{tot}} \leq CSA\left[
 \frac{B}{\varepsilon^{2}}\log\!\left(\frac{eSA}{\delta}\right)
 + \frac{\Kdev^{2}}{\varepsilon}
 \left(1 + \log\!\left(\frac{SA\Kdev}{\varepsilon\delta}\right)\right)^{5}\right].
 \label{eq:unichain-samples}
\end{equation}
On the same event, the additional outputs $\widehat{q}$ and $\widehat{h}$ satisfy
\begin{equation}
 \tspannorm{\widehat{q} - q^{\star}} \leq \Kdev\varepsilon
 \qquad \text{and} \qquad \tspannorm{\widehat{h} - h^{\star}} \leq \Kdev\varepsilon.
 \label{eq:main-bias-estimation}
\end{equation}
\end{corollary}
While the sample bound follows immediately from the explicit Bellman condition bound $\Kerr \leq \Kdev$ by Lemma~\ref{lem:stability}, the bias and action bias estimation guarantees require additional arguments and rely upon unichainedness since weakly communicating MDPs generally have multiple optimal biases (even modulo constant shifts).
This implies that in unichain MDPs the optimal bias can be estimated to $\varepsilon$ accuracy (in the span seminorm) with sample complexity $\tO(SA [\Kdev^2 B \varepsilon^{-2} + \Kdev^3 \varepsilon^{-1}])$, which to the best of our knowledge is a new result not only among model-free algorithms.
We briefly remark that by considering MDPs which have probability $1-\gamma \in (0,1)$ in all state-actions of transitioning to a zero-reward absorbing state, the bias $h^\star$ recovers the discounted value function and we can bound $\Kdev \leq O(\frac{1}{1-\gamma})$, so this can also recover the optimal discounted sample complexity of $\tO(SA(1-\gamma)^{-3}\varepsilon^{-2})$ for estimating the optimal discounted value function \citep{azar_minimax_2013}.

Additionally, under uniform mixing, we have $B \leq 1 + \Kerr \leq 1 + \Kdev \leq 5\tunif$ and $\Kdev \leq 4\tunif$, so the rate simplifies to
$\tO\left(SA[\tunif\varepsilon^{-2} + \tunif^{2}\varepsilon^{-1}]\right)$.
Furthermore when $\varepsilon \leq 1/\tunif$ this becomes $\tO(SA\tunif\varepsilon^{-2})$, matching the minimax lower bound $\Omega(SA \tunif \varepsilon^{-2})$ for the class of $\tunif$-uniformly-mixing MDPs up to logarithmic factors \citep{jin_tight_2021}.
While this has been achieved by model-based approaches \citep{wang_optimal_2024, zurek_spanbased_2024}, to the best of our knowledge this result is the first to do so with a model-free algorithm.

\section{Algorithm}\label{sec:algorithm}

\subsection{Shaping for Average-Reward Planning}
\label{sec:main-algorithm}

Here we present our main algorithm, \Algname{}.
Our algorithm has three main phases: \emph{coarse planning}, \emph{reference estimation}, and \emph{correction planning}. The first and third planning phases call a SAVIA+ subroutine \citep{lee_nearoptimal_2025} which is provided in Appendix \ref{app:saviaplus}. The coarse planning phase computes a reference action-bias $\qref$ which has fixed-point error $\sqrt{\varepsilon}$; as discussed in the proof sketch in Section \ref{sec:proof-sketch}, this coarse fixed-point error is sufficient for variance reduction usage, and also for warm-starting the second planning phase. The reference estimation phase is then used to construct a shaped reward $c \approx r + Pv - \ext v$, where $v = \Mop \qref$ is the value function associated with $\qref$, and $Pv$ is approximated using samples. Solving an MDP with reward $c$ should thus be viewed as a variance-reduced method for solving the original MDP.
The shaped reward $c$ is provided as input for the second correction planning phase, along with the warm start initialization $x_0 = \qref - \ext v$.

\begin{algorithm}[t]
\caption{$\Algname(r, \varepsilon, \delta)$}\label{alg:main}
\small
\begin{algorithmic}[1]
 \Require $\varepsilon \in (0, 1]$, $\delta \in (0, 1)$; a generative model for $P$ and known $r \in [0,1]^{SA}$
 \State Set $\zeta = \delta / 3$ and $\beta = \sqrt{\varepsilon}$
 \Statex \LeftComment{Coarse planning}
 \State $(\qref, \cdot, \cdot) \gets \SAVIAplus(r, \zero, \beta / 16, \zeta)$
 \Statex \LeftComment{Reference estimation}
 \State Set $v(s) = \max_{a} \qref(s, a)$ and $\Bhat = 1 + \spannorm{v}$.
 \State Set $n = \lceil 2^{18} \Bhat \varepsilon^{-2} \log(4 SA / \zeta)\rceil$
 \For{each $(s,a)$}
 \State Draw $n$ samples $S^{(1)}_{sa}, \dots, S^{(n)}_{sa} \sim P(\cdot \mid s, a)$ from the generative model
 \State Compute their average $z(s, a) = \frac{1}{n} \sum_{i = 1}^{n} v(S^{(i)}_{sa})$
 \EndFor
 \State Compute the shaped reward $c(s, a) = r(s, a) + z(s, a) - v(s)$
 \Statex \LeftComment{Correction planning}
 \State Set $x_{0}(s, a) = \qref(s, a) - v(s)$
 \State $(\qout, \cdot, \widehat{\pi}) \gets \SAVIAplus(c, x_{0}, \varepsilon / 64, \zeta)$
 \State Set $\widehat{q} = \qout + \ext v$ and $\widehat{h} = \Mop\widehat{q}$
 \State \Return $(\widehat{\pi},\widehat{q},\widehat{h})$
\end{algorithmic}
\end{algorithm}

We note that the averages $z(s,a)$ can be computed in a streaming fashion in only $O(SA)$ space, by updating the running average and then discarding the sample. The algorithm otherwise only manipulates the vectors $r, \qref, v, z, c, x_0, \qout$ and the stationary deterministic policy $\widehat{\pi}$, all of which can be stored in $O(SA)$ space, and SAVIA+ also uses only $O(SA)$ space, so $\Algname$ only uses $O(SA)$ space.
Also as discussed further in the proof sketch, the coarse planning accuracy $\beta = \sqrt{\varepsilon}$ and this warm start initialization will cause the two planning phases to contribute a lower-order $\widetilde{O}(SA\Kerr^2 \varepsilon^{-1})$ sample usage, meaning that the dominant sample cost is for the reference estimation.
The key guarantee that is needed from the SAVIA+ subroutine is shown in the next subsection, and another subroutine which provides this guarantee could be utilized in its place.

We also remark that we believe it would be straightforward to modify \Algname{} to take a prescribed sample budget $N$ as input instead of a target error $\varepsilon$ by using the SAVIA subroutine \citep{lee_nearoptimal_2025}, which also takes $N$ as input, instead of SAVIA+, and also dividing the sampling budget equally between the three phases.

\subsection{Planning subroutine}
Now we state the planning guarantee, provided by SAVIA+, that is used in the first and third phases. This algorithm is based on stochastic Halpern iteration using recursive variance reduction.
We use exactly the same published sampling, anchoring, and restart schedules of SAVIA+ \citep[Algorithms 1-3]{lee_nearoptimal_2025}, recorded in Algorithm~\ref{alg:saviaplus} in Appendix~\ref{app:saviaplus}.

\begin{proposition}\label{prop:saviaplus-approximate}
Let $P$ be weakly communicating. Suppose $f \in \R^{SA}$ is a reward function and the initialization $x_{0} \in \R^{SA}$ satisfies $\Mop x_{0} = \zero$. Fix target error $\xi > 0$ and failure parameter $\zeta \in (0,1)$.
Suppose there exists $\bar{q} \in \R^{SA}$ with
\begin{equation*}
 \spannorm{\Qop_{f}\bar{q} - \bar{q}} \leq \xi,
 \qquad D = \spannorm{\bar{q} - x_{0}}.
\end{equation*}
Then $\SAVIAplus(f,x_{0},\xi,\zeta)$ terminates almost surely and uses $O(SA)$ space. With probability at least $1 - \zeta$, it returns $(q,y,\pi_{q})$ satisfying
\begin{equation}
 \spannorm{\Qop_{f}q - q} \leq 16\xi
 \label{eq:saviaplus-approximate-residual}
\end{equation}
using at most
\begin{equation}
 CSA\left(1 + \frac{D^{2}}{\xi^{2}}\right)
 \left[1 + \log \left(\frac{SA(1 + D/\xi)}{\zeta}\right)\right]^{5}
 \label{eq:saviaplus-approximate-cost}
\end{equation}
samples.
Furthermore, if $\spannorm{\Qop_{f}\bar{q} - \bar{q}} = 0$, then on the same event we have $\spannorm{q - x_{0}} \leq 4D$.
\end{proposition}
Without changing the algorithm, the above guarantee strengthens the original analysis of SAVIA+ in two ways:
Firstly, instead of giving a complexity bound in terms of the distance of the initialization from an exact fixed point, the Proposition~\ref{prop:saviaplus-approximate} allows for a general comparator $\bar{q}$ which only approximately satisfies the Bellman equation. This is only used for analysis and does not need to be known by the algorithm. As discussed in the next section, it is used to help choose the initialization error term $\spannorm{\bar q - x_0}$ to be small in the weakly communicating case, and this extra generality is not needed in the unichain setting where the optimal action bias is unique.
Secondly, our new requirement $\Mop x_{0} = \zero$ is a small refinement which enables our~\eqref{eq:saviaplus-approximate-cost} to scale with $\frac{\spannorm{\bar q - x_0}}{\xi}$, rather than $\frac{\spannorm{\bar q - x_0} + \spannorm{x_0}}{\xi}$ as in the original SAVIA+ guarantee. This improvement is essential for solving the correction planning subproblem with smaller complexity (via benefiting from a good initialization). Since intuitively $x_0$ is an initial action-value function, $\Mop x_0$ is an initial value function; approximating the Bellman backup would generally incur a sample cost dependent on $\spannorm{\Mop x_0}$, but if it is $\zero$ it can be done exactly.

\section{Proof sketch}
\label{sec:proof-sketch}

Here we sketch the proof of the main Theorem \ref{thm:main}.
To find an $\varepsilon$-optimal policy, it suffices to take a greedy policy $\pi_q$ with respect to some $q$ such that $\spannorm{\Qop(q) - q} \leq \varepsilon$.
This intermediate step is the target of the best existing model-free approaches SAVIA/SAVIA+ \citep{lee_nearoptimal_2025}, which uses $\widetilde{O}(SA \spannorm{h^\star}^2 \varepsilon^{-2})$ samples to do so. 

Now we explain how variance reduction circumvents this issue by computing something other than an $\varepsilon$-fixed-point (modulo constants) of $\Qop$.
For any coarse approximate solution $\qref$, writing $\vref = M \qref$ and estimating a reference $z \approx P \vref$, we can approximate the Bellman backup $\Qop(q)$ by using that
\[
\Qop(q) = r + P \Mop q = r + P(\Mop q - \vref) + P \vref \approx r + P(\Mop q - \vref) + z =: \widetilde{\Qop}(q).
\]
Since $z \neq P\vref$, the variance-reduced operator $\widetilde{\Qop}$ generally has a different fixed-point $\tilde{q}^\star$ than $\Qop$; however, if the error $z - P \vref$ is sufficiently small then (1) we may expect an approximate fixed point of $\widetilde{\Qop}$ to still yield a near-optimal policy for the original MDP.
Furthermore, if $\qref$ is close to $\tilde{q}^\star$, then (2) an algorithm which uses sample-based evaluations of $\widetilde{\Qop}(q)$ to find such an approximate solution should be more sample efficient, because it should only need additional samples for estimating the difference $\Mop q - \vref$ and this difference is small if $q$ (roughly) stays within the $\spannorm{\cdot}$-neighborhood of radius $\spannorm{\qref -\tilde{q}^\star} $ of $\tilde{q}^\star$.

\paragraph{Correction planning}
Now we try to make these key points (1) and (2) more precise. We start with (2) and ask what sample-based algorithm should be used to find an approximate fixed point of $\widetilde{\Qop}$, and in particular whether we can reuse existing methods.
While $\widetilde{\Qop}$ does not directly have the form of a Bellman operator with a known reward function, 
letting $c = r + z - \ext \vref$, then for any $q \in \R^{SA}$ we have
\begin{equation*}
    \Qop_c (q - \ext \vref)  = (r + z - \ext \vref) + P \Mop (q - \ext \vref)  = r + P (\Mop q - \vref ) + z - \ext \vref  = \widetilde{\Qop}(q) - \ext \vref.
\end{equation*}
Here we used that $\Mop (q-\ext \vref) = \Mop q - \vref$, since $\ext \vref$ is constant across actions in each state. Thus the variance-reduced operator $\widetilde{\Qop}$ is equivalent after this additive coordinate change to the Bellman operator $\Qop_c$ with the reshaped reward $c$.
In particular, $\tilde{q}^\star$ is a fixed point of $\widetilde{\Qop}$ if and only if $\tilde{q}^\star - \ext \vref$ is a fixed point of $\Qop_c$, so if $\qref \approx \tilde{q}^\star$ we should initialize the correction planning with $\qref - \ext \vref$, which is exactly our choice of $x_0$ in Algorithm \ref{alg:main}.
This connection is useful because we can apply the existing SAVIA+ algorithm \citep{lee_nearoptimal_2025} to the known reshaped reward $c$, rather than develop a bespoke method for $\widetilde{\Qop}$.
Using our refined Proposition~\ref{prop:saviaplus-approximate}, its sample complexity for finding an $\varepsilon$-fixed-point of $\Qop_c$ from initialization $x_0$ is bounded as
\[
\widetilde{O}\left(SA  \left( 1+ \frac{\spannorm{q^\star_c - x_0}^2}{\varepsilon^2}\right) \right),
\]
which takes advantage of that the initial backup estimate is exact because $\Mop x_0 = \zero$.\footnote{Again, this exact backup sample efficiency improvement is not unique to reward shaping; from the construction of $\widetilde{\Qop}$ we have the side information that $\widetilde{\Qop}(\qref) = r + z$ exactly, so this information could be incorporated into SAVIA's recursive backup estimators. However once again reward shaping enables direct application without modifications.}
Hence this will be lower order in $\varepsilon$ if $\spannorm{q^\star_c - x_0} = \spannorm{q^\star_c - \qref + \ext \vref}$ scales with $O(\varepsilon^a)$ for some $a > 0$.

\paragraph{Reference estimation}
Now we discuss point (1), which in terms of our reward-shaped operator can be rephrased as determining conditions under which an approximate fixed point of $\Qop_c$ yields a near-optimal policy for the original reward.
We can easily calculate (see Lemma \ref{lem:reward-shaping-uniform-gain}) that for any policy $\pi \in \PiSR$,
\begin{align*}
    \rho_c^\pi &= \Pinf_\pi c_\pi = \Pinf_\pi \Pi_\pi (r + z - \ext \vref) = \Pinf_\pi r_\pi +  \Pinf_\pi \Pi_\pi (z - P \vref) +  \Pinf_\pi \Pi_\pi (P \vref  - \ext \vref) \\
    &= \rho_r^\pi + \Pinf_\pi \Pi_\pi (z - P \vref),
\end{align*}
that is, the gain difference between the true and reshaped rewards is bounded by the error $z - P \vref$ weighted by the policy's stationary distribution. This is the key step which determines the sample size used to compute the reference $z$, since we need the above error to be $O(\varepsilon)$. Letting $n$ be the number of samples used per state-action, it can be bounded in a sharp way as
\begin{align}
    \Pinf_\pi \Pi_\pi |z - P \vref| \lesssim \frac{1}{\sqrt{n}}\Pinf_\pi \Pi_\pi \sqrt{\Var_P(\vref)} \leq \frac{1}{\sqrt{n}} \sqrt{2\spannorm{\vref} ( \spannorm{\Top \vref - \vref}+1)}, \label{eq:pf_sketch_shaping_tv_error}
\end{align}
where $\lesssim$ is Bernstein's inequality applied row-wise and hiding logarithmic factors and lower-order terms, and the next inequality is a new total-variance bound which notably only requires small fixed-point error rather than $\vref$ to satisfy a Bellman equation (see Lemma \ref{lem:variance}). 
For the RHS of~\eqref{eq:pf_sketch_shaping_tv_error} to be sufficiently small when $n = \widetilde{\Theta}(\spannorm{h^\star} \varepsilon^{-2})$, it suffices for $\vref$ to have $\spannorm{\vref} \leq O(\spannorm{h^\star})$ and $\spannorm{\Top \vref - \vref } \leq O(1)$.

\paragraph{Coarse planning and Bellman sharpness}
In resolving points (1) and (2), the above two paragraphs identified several requirements for the coarse solution $\qref$ and the $\vref = \Mop \qref$ it induces.
Both $\spannorm{\vref} \leq O(\spannorm{h^\star})$ and $\spannorm{\Top \vref - \vref} \leq O(1)$ can be easily achieved (with lower-order sample complexity) by using another call to SAVIA+ with error parameter $\varepsilon^{b}$ for some $b < 1$. However, the main requirement for correction planning to consume lower-order complexity was the initialization distance bound $\spannorm{q_c^\star - x_0} \leq O(\varepsilon^a)$ in $\varepsilon$, which is not in general guaranteed nonasymptotically for (stochastic) Halpern iteration, since it only immediately gives a rate for reducing fixed-point error. Specifically, SAVIA+ called with initialization $\zero$ and error parameter $\varepsilon^b$ (for the original reward function) will output $\qref$ with $\spannorm{\Qop \qref - \qref} \leq \varepsilon^b$ in $\widetilde{O}(SA (\spannorm{h^\star} + 1)^2 \varepsilon^{-2b} )$ samples.

Converting this to solution distance is the essential step where we make use of Bellman sharpness.
With $x_0 = \qref - \ext \vref$, we have
\begin{align*}
    \Qop_c(x_0) &= r + P \Mop (\qref - \ext \vref) + z - \ext \vref  = r + P \Mop \qref + z - P \vref - \ext \vref \\
    &= \qref  + \ext \rho^\star + \left(\Qop(\qref) - \qref - \ext \rho^\star \right) + (z - P \vref) - \ext \vref \\
    &= x_0 + \ext \rho_c^\star + \underbrace{\left(\Qop(\qref) - \qref - \ext \rho^\star \right)}_{\text{(I)}} + \underbrace{(z - P \vref)}_{\text{(II)}} + \underbrace{(\ext \rho^\star - \ext \rho^\star_c)}_{\text{(III)}}.
\end{align*}
Thus we can bound the fixed-point error at initialization, $\spannorm{\Qop_c(x_0) - x_0}$, by bounding these three recognizable error terms in $\infnorm{\cdot}$, and then we can use Bellman sharpness of $\Qop_c$ to turn this into a bound on $\spannorm{q_c^\star - x_0}$:
term (I) is the original-reward fixed-point error of $\qref$ which is $\varepsilon^b$, term (II) is the reference estimation error which is $\widetilde{O}(\sqrt{\spannorm{h^\star}} \varepsilon)$, and term (III) is bounded above by $O(\varepsilon)$. Consequently, letting $\Kerr_c$ be the Bellman conditioning of $\Qop_c$ we have
\begin{equation*}
    \spannorm{q_c^\star - x_0} \leq \widetilde{O}\left(\Kerr_c \varepsilon^b + \Kerr_c \varepsilon\sqrt{\spannorm{\vref}} \right).
\end{equation*}
Ignoring logarithmic factors, the three phases of the algorithm then contribute sample costs
\begin{align*}
    N_{\mathrm{tot}} \lesssim \underbrace{SA \frac{\spannorm{h^\star}^2}{\varepsilon^{2b}}}_{\text{coarse planning}} + \underbrace{SA \frac{1+\spannorm{h^\star}}{\varepsilon^2}}_{\text{reference est.}} + \underbrace{\frac{\Kerr_c^2 \varepsilon^{2b} + \Kerr_c^2 \spannorm{h^\star} \varepsilon^2}{\varepsilon^2}}_{\text{correction planning}}.
\end{align*}
We then can balance the $\varepsilon$ dependencies of the two planning terms by setting $b = \frac{1}{2}$, making them both $O(\varepsilon^{-1})$ in $\varepsilon$.

\paragraph{Original sharpness refinement}
This above argument is arguably the most natural and is already sufficient for our minimax-optimal corollaries for the unichain and uniformly mixing cases, since there the Bellman conditioning is bounded independently of the reward function so $\Kerr_c \leq \Kdev \leq O(\tunif)$. However, this is insufficient for the weakly communicating case, and furthermore this breaks our desired modularity, since our goal is to develop an algorithm that depends only on the actual value of the Bellman conditioning $\Kerr$ of the original MDP.
It is indeed possible to perform these steps in a different order so that we only apply Bellman sharpness of the original $\Qop$ to find an original-reward Bellman solution $q^\dagger$, and then we can use $q^\dagger$ and $z$ to construct $\bar q$ which is an approximate solution for $\Qop_c$ in the sense that $\spannorm{\Qop_c \bar q - \bar q} \leq \varepsilon$, which is still sufficient for use in our generalized SAVIA+ analysis Proposition \ref{prop:saviaplus-approximate}. Along the way we also use another total-variance argument to slightly improve the error contributed by $z - P \vref$ from $\Kerr_c^2 \spannorm{h^\star}$ to $\Kerr_c^2$, which does not alter the optimal choice $b = \frac{1}{2}$. We refer to Lemma \ref{lem:shaped-comparator} for the detailed argument.

\section{Proof of main theorem}

The next three subsections individually analyze the coarse planning, reference estimation, and correction planning algorithm phases, respectively, and then we will combine these results to complete the proof.

Throughout the proof we define
    $\lgf = 1 + \log\left(\frac{SA\Kerr}{\varepsilon\delta}\right)$.
We provide some auxiliary lemmas that will be used within the proof. Their proofs are deferred to Appendix \ref{app:auxiliary_lemmas}.
We state the following standard relationship between fixed-point error and the gain of a corresponding greedy policy. While a related bound appears in \citet[Theorem 8.5.5]{puterman_markov_1994}, we give a direct proof for completeness.
\begin{lemma}\label{lem:certificate}
For a reward function $f \in \R^{SA}$ and state-action function $q \in \R^{SA}$, set $v(s) = \max_{a} q(s, a)$ and let $\pi_{q}$ be greedy with respect to $q$. Then
\begin{enumerate}
    \item We have
    \begin{equation*}
        \min_{s,a} (\Qop_f q  - q)(s,a)\one \leq \rho_f^{\pi_q} \leq \rho_f^\star \leq \max_{s,a} (\Qop_f q  - q)(s,a)\one,
    \end{equation*}
    so in particular $\rho_f^{\pi_q} \geq \rho^\star_f - \spannorm{\Qop_f q - q}$.
    \item $\spannorm{\Top_f v - v} \leq \spannorm{\Qop_f q - q}$.
\end{enumerate}
\end{lemma}

We also make use of the following simple linearization lemma.
\begin{lemma}\label{lem:bellman-linearization}
Fix any finite MDP and reward function $f$. For any two state-action functions $q_{1},q_{2}$, there exists $\pi \in \PiSR$ such that
\begin{equation}
 \Mop q_{1} - \Mop q_{2} = \Pi_{\pi}(q_{1} - q_{2})
 \qquad \text{and}\qquad \Qop_{f}q_{1} - \Qop_{f}q_{2} = P^{\pi}(q_{1} - q_{2}).
 \label{eq:bellman-linearization}
\end{equation}
\end{lemma}

\subsection{Coarse planning}

\begin{lemma}\label{lem:coarse-planning}
    Let $\qref$ be the action bias returned by $\SAVIAplus(r, \zero, \beta / 16, \zeta)$. With probability at least $1 - \zeta$, the state vector $v(s) = \max_{a} \qref(s, a)$ and the observed quantity $\Bhat = 1 + \spannorm{v}$ satisfy
    \begin{equation}
        \spannorm{\Qop \qref - \qref} \leq \beta, \qquad
        \spannorm{\qref} \leq 4B, \qquad \spannorm{v} \leq 4B, \qquad 1 \leq \Bhat \leq 5B,
        \label{eq:reference-span-cost}
    \end{equation}
    and use a total number of generative model samples bounded by
    \begin{equation*}
        N_{\mathrm{coarse}} \leq CSA \frac{B^{2}}{\varepsilon} \lgf^{5}.
    \end{equation*}
\end{lemma}
\begin{proof}
    Applying Proposition \ref{prop:saviaplus-approximate} with $\xi = \beta/16$ to the original reward $f = r$ and with the exact comparator $\bar q = q^\star$ (noting that $\zero$ obviously satisfies the requirement that $\max_{a} \zero(s,a) = 0$), we immediately obtain that on an event with probability at least $1 - \zeta$ we have $\spannorm{\Qop \qref - \qref} \leq \beta$, $\spannorm{\qref - \zero} \leq 4 \spannorm{q^{\star} - \zero}$, and the total number of samples $N_{\mathrm{coarse}}$ from the generative model is bounded by
    \begin{equation*}
        N_{\mathrm{coarse}} \leq C SA \left(1 + \frac{\tspannorm{q^{\star} - \zero}^{2}}{\beta^{2}}\right)
 \left[1 + \log\left(\frac{SA(1 + \tspannorm{q^{\star} - \zero} / \beta)}{\zeta}\right)\right]^{5}.
    \end{equation*}

    First, since $\spannorm{M q} \leq \spannorm{q}$ for any $q : \S \times \A \to \R$, and also $\spannorm{q^{\star}} = \spannorm{r - \ext \rho^{\star}_{r} + P h^{\star}} \leq 1 + \spannorm{h^{\star}}$, the fact $\spannorm{\qref - \zero} \leq 4 \spannorm{q^{\star} - \zero}$ implies that
    \begin{equation*}
        \spannorm{v} \leq 4 \spannorm{q^{\star}} \leq 4(\spannorm{h^{\star}} + 1) = 4B,
    \end{equation*}
    and consequently $\Bhat = 1 + \spannorm{v} \leq 5B$ (all on the good event).

    Next, simplifying the bound on $N_{\mathrm{coarse}}$ (also under the good event), Lemma \ref{lem:solution-span-bound} gives $\spannorm{q^{\star}} \leq \Kerr$. Since $\beta = \sqrt{\varepsilon} \leq 1$, we can bound
    \begin{equation*}
        1 + \log\!\left(\frac{SA(1 + \tspannorm{q^{\star} - \zero} / \beta)}{\zeta}\right) \leq C\ell
    \end{equation*}
    (since $\Kerr \geq 1$ and $\zeta = \delta / 3$). Using that $\spannorm{q^{\star}} \leq B$ in the prefactor gives $N_{\mathrm{coarse}} \leq CSA \frac{B^{2}}{\varepsilon} \lgf^{5}$ as desired.
\end{proof}

\subsection{Reference estimation}

The following Bellman total-variance lemma is similar to past arguments but only requires $v$ to have small (undiscounted) fixed-point error.
\begin{lemma}\label{lem:variance}
If $\spannorm{v} \leq V$ and $\spannorm{\Top v - v} \leq \eta$, then for every $\pi \in \PiSR$, we have componentwise
\begin{equation}
 \Pinf^{\pi} \Var_{P}(v) \leq 2 V(1 + \eta) \one.
 \label{eq:weighted-variance}
\end{equation}
\end{lemma}

\begin{proof}
Fix $\pi \in \PiSR$.
At a state $s$ maximizing $v$, since $r \leq \one$, we have
\[(\Top v)(s) - v(s) = \max_{a}\{r(s,a) + P_{sa}v - v(s)\} \leq 1.\]
Combining with $\spannorm{\Top v - v} \leq \eta$ then yields that $\Top v - v \leq (1 + \eta) \one$. Now set $w = (\max_{s} v(s)) \one - v$, so $\zero \leq w \leq V \one$. Since $r \geq \zero$, each row satisfies $w(s) - P_{sa} w = P_{sa} v - v(s) \leq (\Top v - v)(s) \leq 1 + \eta$. The matrix $\Pinf^{\pi}$ is row-stochastic and satisfies $\Pinf^{\pi} P = \Pinf^{\pi} \ext$ by Appendix~\ref{app:identities}. Using these facts and invariance of variance under constant shifts gives the following componentwise inequalities:
\begin{align*}
 \Pinf^{\pi} \Var_{P}(v)
 &= \Pinf^{\pi} \Var_{P}(w)
 = \Pinf^{\pi}\bigl[P(w^{\circ 2}) - (Pw)^{\circ 2}\bigr] \\
 &= \Pinf^{\pi}\bigl[(\ext w)^{\circ 2} - (Pw)^{\circ 2}\bigr] \\
 &= \Pinf^{\pi}\bigl[2(\ext w) \circ (\ext w - Pw) - (\ext w - Pw)^{\circ 2}\bigr]
 \leq \Pinf^{\pi}\bigl[2(\ext w) \circ (\ext w - Pw)\bigr] \\
 & \leq 2(1 + \eta) \Pinf^{\pi} \ext w
 \leq 2 V(1 + \eta) \one.
\end{align*}
\end{proof}

\begin{lemma}\label{lem:reference-batch}
Condition on all history used to construct $v$, and choose $n$ as in Algorithm~\ref{alg:main}. Let $L_{0} = \log(4SA/\zeta)$ and $e = z - Pv$.
With conditional probability at least $1 - \zeta$,
\begin{equation}
 |e| \leq \sqrt{\frac{2L_{0}}{n}}\sqrt{\Var_{P}(v)}
       + \frac{L_{0}\spannorm{v}}{3n}\one.
 \label{eq:batch-small}
\end{equation}
\end{lemma}
\begin{proof}
For each $s \in \S, a \in \A$, we can apply the scalar Bernstein inequality \citep[Chapter 2.8]{boucheron_concentration_2013} to each average $\frac{1}{n} v(S^{(i)}_{sa})$. The random variables $(S^{(i)}_{sa})_{i}$ are independent and identically distributed with with variance $\Var_{P_{sa}}(v)$ and and range $\spannorm{v}$. Then we can take a union bound over all $SA$ state-action pairs.
\end{proof}

Now we show that under the above concentration event (and hence not requiring a union bound/etc. over policies), we have a uniform preservation of the gains of all policies between the true reward $r$ and the shaped reward $c$.
\begin{lemma} \label{lem:reward-shaping-uniform-gain}
    Let $\Bhat = 1 + \spannorm{v}$ and $n = \lceil2^{18} \Bhat \varepsilon^{-2} \log(4 SA / \zeta)\rceil$. Construct $z$ and $c$ as in Algorithm~\ref{alg:main} and let $e = z - Pv$.
    If 
    \begin{equation*}
        \left|e \right| \leq \sqrt{\frac{2 \log(4SA/\zeta) \Var_P(v)}{n}} + \frac{\log(4SA/\zeta) \spannorm{v}}{3n}\one \quad \text{and}\quad \spannorm{\Top v - v} \leq 1,
    \end{equation*}
    then for all $\pi \in \PiSR$,
    \begin{equation*}
        \infnorm{\rho_{c}^{\pi} - \rho_{r}^{\pi}} \leq \frac{\varepsilon}{16}.
    \end{equation*}
\end{lemma}
\begin{proof}
Fix $\pi \in \PiSR$. The identities in Appendix~\ref{app:identities} give
\begin{equation*}
    \rho_{c}^{\pi}
    = \Pi_{\pi} \Pinf^{\pi} c
    = \Pi_{\pi} \Pinf^{\pi} \left(r + Pv - \ext v + e\right)
    = \rho_{r}^{\pi} + \Pi_{\pi} \Pinf^{\pi} e,
\end{equation*}
since $\Pinf^{\pi}(Pv - \ext v) = \zero$. Consequently,
\begin{equation*}
    \left|\rho_{c}^{\pi} - \rho_{r}^{\pi}\right| \leq \Pi_{\pi} \Pinf^{\pi} |e|.
\end{equation*}
Abbreviate $L_{0} = \log(4 SA / \zeta)$. Using the bound on $|e|$, Cauchy-Schwarz applied to each row of the row-stochastic $\Pinf^{\pi}$, and Lemma~\ref{lem:variance} with $V = \spannorm{v}$ and $\eta = 1$, we obtain componentwise
\begin{align*}
    \Pinf^{\pi} |e|
    & \leq \sqrt{\frac{2 L_{0}}{n}} \Pinf^{\pi} \sqrt{\Var_{P}(v)}
      + \frac{L_{0} \spannorm{v}}{3 n} \one \\
    & \leq \sqrt{\frac{2 L_{0}}{n}} \sqrt{\Pinf^{\pi} \Var_{P}(v)}
      + \frac{L_{0} \spannorm{v}}{3 n} \one \\
    & \leq \left(\sqrt{\frac{2 L_{0}}{n}} \sqrt{4 \spannorm{v}}
      + \frac{L_{0} \spannorm{v}}{3 n}\right) \one \\
    & \leq \left(\sqrt{\frac{2 L_{0}}{n}} \sqrt{4 \Bhat}
      + \frac{L_{0} \Bhat}{3 n}\right) \one \\
    & \leq \left(\frac{2 \sqrt{2}}{2^{9}} + \frac{1}{3 \cdot 2^{18}}\right) \varepsilon \one
      < \frac{\varepsilon}{16} \one
\end{align*}
by the choice of $n$ and $\varepsilon \leq 1$. Since $\Pi_{\pi}$ is row-stochastic, this yields $\infnorm{\rho_{c}^{\pi} - \rho_{r}^{\pi}} \leq \varepsilon / 16$. The bound holds simultaneously for all $\pi \in \PiSR$ under the same assumptions on $|e|$ and $v$.
\end{proof}

\subsection{Correction planning}

The following Bellman total-variance lemma, like Lemma \ref{lem:variance} from the previous subsection, also uses fixed-point error. The reason discounting is used here is because discounting is used in the next lemma to construct the approximate comparator $\bar q$. This lemma therefore will be used to bound a certain fixed-point error of $\bar q$ in a sharp way.

\begin{lemma}\label{lem:resolvent-variance}
Suppose $\spannorm{v} \leq V$ and $\spannorm{\Top v - v} \leq \eta$. Then for every $\pi \in \PiSR$ and $\gamma \in (0,1)$,
\begin{equation}
 \infnorm{(I - \gamma P^{\pi})^{-1} \sqrt{\Var_{P}(v)}}
 \leq \sqrt{\frac{V^{2}}{\gamma(1 - \gamma)}
              + \frac{2 V(1 + \eta)}{(1 - \gamma)^{2}}}.
 \label{eq:resolvent-variance}
\end{equation}
\end{lemma}
\begin{proof}
As in the proof of Lemma~\ref{lem:variance}, let
$w = (\max_{s} v(s)) \one - v$ and $u = \ext w$. Then clearly $\zero \leq w \leq V \one $ so we also have
\begin{equation*}
    \zero \leq u \leq V \one.
\end{equation*}
Also
\begin{equation*}
    u - P^{\pi}u = \ext w - P \Pi_\pi \ext w = \ext w - Pw = Pv - \ext v \leq (1 + \eta) \one.
\end{equation*}
Then by analogous steps we obtain the componentwise bound
\begin{align*}
 \Var_{P}(v) = \Var_{P^\pi}(u)
 &= P^{\pi}u^{\circ 2} - (P^{\pi}u)^{\circ 2} \\
 &= (P^{\pi} - I)u^{\circ 2} + 2u \circ (u - P^{\pi}u) - (u - P^{\pi}u)^{\circ 2} \\
 &\leq (P^{\pi} - I)u^{\circ 2} + 2 V(1 + \eta) \one
\end{align*}
where the final inequality uses the two previous displays.
Now let $R_{\gamma}^{\pi} = (I - \gamma P^{\pi})^{-1}$.
Since $R_{\gamma}^{\pi} \geq 0$ elementwise, $R_{\gamma}^{\pi} \one = (1 - \gamma)^{-1} \one$, and by a standard calculation
$R_{\gamma}^{\pi}(P^{\pi} - I) = \gamma^{-1}((1 - \gamma)R_{\gamma}^{\pi} - I)$, we can calculate
\begin{align*}
 R_{\gamma}^{\pi} \Var_{P}(v)
 & \leq R_{\gamma}^{\pi} \left( (P^{\pi} - I)u^{\circ 2} + 2 V(1 + \eta) \one \right)\\
 &\leq \gamma^{-1}\bigl((1 - \gamma)R_{\gamma}^{\pi} u^{\circ 2} - u^{\circ 2}\bigr)
       + \frac{2 V(1 + \eta)}{1 - \gamma} \one \\
 &\leq \left(\frac{V^{2}}{\gamma}
       + \frac{2 V(1 + \eta)}{1 - \gamma}\right) \one.
\end{align*}
Finally, by Jensen's inequality (since each row of $(1-\gamma) R_\gamma^\pi$ is a probability distribution and $\sqrt{\cdot}$ is concave) we have elementwise
\begin{equation*}
R_\gamma^\pi \sqrt{ \Var_{P}(v)} \leq \frac{1}{1-\gamma} \sqrt{(1-\gamma) R_\gamma^\pi \Var_{P}(v)} = \frac{1}{\sqrt{1-\gamma}}\sqrt{ R_\gamma^\pi \Var_{P}(v)}
\end{equation*}
which can be combined with the previous display to yield the desired conclusion.
\end{proof}

The following lemma provides some bounds that are used as inputs for the correction planning analysis Lemma \ref{lem:correction-planning} as well as the proof of the bias estimation Corollary~\ref{cor:main-unichain}.

\begin{lemma}\label{lem:shaped-comparator}
Suppose the coarse-planning conclusions~\eqref{eq:reference-span-cost} and Bernstein bound~\eqref{eq:batch-small} hold. Let $c = r + z - \ext v$ and $x_{0} = \qref - \ext v$.
Then there exist $q^{\dagger} \in \Sol_{r}$ and $\bar{q} \in \R^{SA}$ such that
\begin{align}
 \spannorm{\qref - q^{\dagger}} &\leq \Kerr\sqrt{\varepsilon},\label{eq:coarse-near-solution}\\
 \spannorm{\bar{q} + \ext v - q^{\dagger}} &\leq \frac{\Bhat\varepsilon}{32},  \label{eq:b-bound} \\
 \spannorm{\Qop_{c}\bar{q} - \bar{q}} &\leq \frac{\varepsilon}{64}, \label{eq:shaped-comparator}\\
 \spannorm{\bar{q} - x_{0}} &\leq \Kerr\sqrt{\varepsilon} + \frac{5B\varepsilon}{32}.
 \label{eq:correction-distance}
\end{align}
\end{lemma}
\begin{proof}
By Lemma~\ref{lem:solution-distance-attainment}, choose $q^{\dagger}$ attaining $\dist(\qref, \Sol_{r})$. The Bellman sharpness condition~\eqref{eq:global-error-bound} combined with the coarse-planning conclusions~\eqref{eq:reference-span-cost} immediately gives~\eqref{eq:coarse-near-solution}.

Next set $V = \spannorm{v}$ and $\gamma = 1 - 1/(2\Bhat)$. Note that since $\Bhat \geq 1$, we have $\gamma \in [\frac{1}{2}, 1)$. By standard arguments the mapping
\begin{equation*}
 b \mapsto e + \gamma P\bigl[\Mop(q^{\dagger} + b) - \Mop q^{\dagger}\bigr]
\end{equation*}
is a $\gamma$-contraction in the infinity norm, so it has a unique fixed point $b$ satisfying
\begin{align}
    b &= e + \gamma P \bigl[\Mop(q^{\dagger} + b) - \Mop q^{\dagger}\bigr] \nonumber\\
    & = e + \gamma P^\pi \bigl[(q^{\dagger} + b) - q^{\dagger}\bigr]  = e + \gamma P^\pi b \nonumber \\
    &= (I - \gamma P^{\pi})^{-1}e,  \label{eq:comparator-resolvent}
\end{align}
where the second equality is by the linearization Lemma~\ref{lem:bellman-linearization} for some stationary randomized policy $\pi$, and then the final equality is by rearranging.
By Lemma~\ref{lem:certificate} applied to the coarse-planning conclusion~\eqref{eq:reference-span-cost} that $\spannorm{\Qop \qref  - \qref } \leq \beta$,
we have $\spannorm{\Top v - v} \leq \beta = \sqrt{\varepsilon} \leq 1$.
Since $\gamma \geq 1/2$ and $V \leq \Bhat$, Lemma~\ref{lem:resolvent-variance} implies
\begin{equation*}
 \infnorm{(I - \gamma P^{\pi})^{-1}\sqrt{\Var_{P}(v)}}
 \leq \sqrt{4\Bhat V^{2} + 16\Bhat^{2}V}
 \leq \sqrt{20}\Bhat\sqrt{V}.
\end{equation*}
Note that the resolvent $(I - \gamma P^{\pi})^{-1}$ is elementwise nonnegative and has $ (I - \gamma P^{\pi})^{-1} \one = 2\Bhat\one$. Now applying the Bernstein bound~\eqref{eq:batch-small} and $n \geq 2^{18}\Bhat\varepsilon^{-2}L_{0}$, we then obtain
\begin{align}
 \infnorm{b}
 &\leq 2\sqrt{10}\Bhat\sqrt{\frac{VL_{0}}{n}}
       + \frac{2\Bhat VL_{0}}{3n}\nonumber\\
 &\leq \left(\frac{\sqrt{10}}{256} + \frac{1}{393216}\right)\Bhat\varepsilon
 < \frac{\Bhat\varepsilon}{64}.
 \label{eq:comparator-perturbation}
\end{align}
Also this implies $\spannorm{b} \leq 2\infnorm{b} \leq \frac{\Bhat\varepsilon}{32}$, giving~\eqref{eq:b-bound}.

Now we define $\bar{q} = q^{\dagger} + b - \ext v$. Recalling that $\Qop q^{\dagger} - q^{\dagger} = \ext \rho_{r}^{\star}$ because it is a Bellman solution, and since $\Mop(q - \ext v) = \Mop q - v$,
we have
\begin{equation*}
 \Qop_{c}\bar{q} - \bar{q}
 = \ext \rho_{r}^{\star} + e + P^{\pi}b - b
 = \ext \rho_{r}^{\star} + (1-\gamma) P^{\pi}b
\end{equation*}
where the final equality is because
\begin{equation*}
    I + (P^{\pi} - I)(I - \gamma P^{\pi})^{-1} = (1-\gamma)P^\pi  (I - \gamma P^{\pi})^{-1}.
\end{equation*}
Hence after taking $\spannorm{\cdot}$ of both sides and since $\spannorm{\ext \rho_{r}^{\star}} = 0$ we have that
\[
\spannorm{\Qop_{c}\bar{q} - \bar{q}} = \spannorm{(1-\gamma)P^{\pi}b} \leq (1-\gamma)  \spannorm{b}  \leq \varepsilon/64.
\]
This proves~\eqref{eq:shaped-comparator}.

Finally, adding~\eqref{eq:coarse-near-solution},
\begin{equation*}
    \spannorm{\bar q - x_0} =\spannorm{q^\dagger + b - \ext v - \qref + \ext v} \leq \spannorm{q^\dagger - \qref} + \spannorm{b} \leq \Kerr \sqrt{\varepsilon} + \frac{\Bhat\varepsilon}{32},
\end{equation*}
and then by using $\Bhat \leq 5B$ we obtain~\eqref{eq:correction-distance}.
\end{proof}

\begin{lemma}\label{lem:correction-planning}
Condition on the history through reference estimation satisfying the coarse and Bernstein events. With conditional probability at least $1 - \zeta$, the correction planning $\SAVIAplus(c, x_{0}, \varepsilon / 64, \zeta)$ returns $\qout$ satisfying
\begin{equation}
 \spannorm{\Qop_{c}\qout - \qout} \leq \frac{\varepsilon}{4}, \label{eq:correction-residual}
\end{equation}
and uses a number of samples $N_{\mathrm{corr}}$ bounded as
\begin{equation}
    N_{\mathrm{corr}} \leq CSA\left(\frac{\Kerr^{2}}{\varepsilon} + B^{2}\right)\lgf^{5}.
 \label{eq:correction-cost}
\end{equation}
\end{lemma}
\begin{proof}
The input $x_0$ satisfies $\Mop x_{0} = \zero$. Hence we can apply Proposition~\ref{prop:saviaplus-approximate} with $\xi = \varepsilon/64$ and the comparator $\bar q$ in Lemma~\ref{lem:shaped-comparator}. By the final part~\eqref{eq:correction-distance} of Lemma~\ref{lem:shaped-comparator}, $R = \spannorm{\bar{q} - x_{0}}$ satisfies
\begin{equation*}
 1 + \frac{R^{2}}{\xi^{2}}
 \leq 1 + \frac{64^2}{\varepsilon^2}  2 \left(\Kerr^2 \varepsilon + \frac{5^2 B^2 \varepsilon^2}{32^2}\right)
 \leq C\left(\frac{\Kerr^{2}}{\varepsilon} + B^{2}\right).
\end{equation*}
Additionally using $B \leq 2\Kerr$ by Lemma \ref{lem:solution-span-bound} and $\zeta = \delta/3$, we have
\begin{equation*}
    1 + \log \left(\frac{SA(1 + R/\xi)}{\zeta}\right) \leq C\lgf.
\end{equation*}
This yields both desired conclusions.
\end{proof}

\subsection{Combining the three phases}
\begin{proof}[Proof of Theorem~\ref{thm:main}]
Let $E_{1}$ be the coarse-planning event, $E_{2}$ the reference Bernstein event, and $E_{3}$ the correction-planning event. Lemmas~\ref{lem:coarse-planning},~\ref{lem:reference-batch}, and~\ref{lem:correction-planning}, with conditional failure probabilities at most $\zeta = \delta/3$, give
$\P(E_{1} \cap E_{2} \cap E_{3}) \geq 1 - \delta$.
On this event we have the residual bound $\spannorm{\Qop_{c}\qout - \qout} \leq \frac{\varepsilon}{4}$ of~\eqref{eq:correction-residual} from Lemma \ref{lem:correction-planning}.
Lemma~\ref{lem:certificate} then implies that
$\rho_{c}^{\star} - \rho_{c}^{\widehat{\pi}} \leq \frac{\varepsilon}{4} \one$.
Also on this event, the conclusion of Lemma~\ref{lem:reward-shaping-uniform-gain} holds for every policy and state, since $E_2$ provides its reference estimation input and the coarse planning event $E_1$, combined with Lemma~\ref{lem:certificate}, implies that $\spannorm{\Top v - v} \leq \sqrt{\varepsilon} \leq 1$.
Hence also $|\rho_{c}^{\star} - \rho_{r}^{\star}| \leq \frac{\varepsilon}{16} \one$. Consequently, componentwise,
\begin{equation*}
 \rho_{r}^{\star} - \rho_{r}^{\widehat{\pi}}
 \leq |\rho_{r}^{\star} - \rho_{c}^{\star}|
 + \rho_{c}^{\star} - \rho_{c}^{\widehat{\pi}}
 + |\rho_{c}^{\widehat{\pi}} - \rho_{r}^{\widehat{\pi}}|
 \leq \frac{3\varepsilon}{8} \one \leq \varepsilon \one.
\end{equation*}
The reference batch has sample cost $SA n \leq CSA B\varepsilon^{-2}\log(eSA/\delta)$, since $\Bhat \leq 5B$. Adding the coarse planning sample cost $CSA B^{2}\varepsilon^{-1}\lgf^{5}$ and the correction planning sample cost~\eqref{eq:correction-cost}, we have that the total number of samples $N_{\mathrm{tot}}$ is bounded as
\begin{align*}
    N_{\mathrm{tot}} &\leq N_{\mathrm{coarse}} + SA n + N_{\mathrm{corr}} \\
    & \leq CSA \left[\frac{B^{2}}{\varepsilon} \lgf^{5} + B\varepsilon^{-2}\log(eSA/\delta) + \left(\frac{\Kerr^{2}}{\varepsilon} + B^{2}\right)\lgf^{5} \right].
\end{align*}
Simplifying further, Lemma \ref{lem:solution-span-bound} implies $B \leq 2\Kerr$, so using $\varepsilon \leq 1$, we have
\begin{equation*}
 \frac{B^{2}}{\varepsilon} + \frac{\Kerr^{2}}{\varepsilon} + B^{2}
 \leq \frac{2B^{2} + \Kerr^{2}}{\varepsilon}
 \leq \frac{9\Kerr^{2}}{\varepsilon}.
\end{equation*}
Absorbing the constant into $C$ proves the bound~\eqref{eq:main-samples} on $N_{\mathrm{tot}}$.

Finally we justify almost-sure termination and the space bound. (These arguments do not assume $E_{1} \cap E_{2} \cap E_{3}$.)
The coarse planning call $\SAVIAplus(r, \zero, \beta / 16, \zeta)$ terminates by Proposition~\ref{prop:saviaplus-approximate}. Hence $v$ and the reference batch are finite almost surely. The correction planning call $\SAVIAplus(c, x_{0}, \varepsilon / 64, \zeta)$ also terminates almost surely. All reference averages and SAVIA+ updates are computed in a streaming fashion, and all stored arrays have $O(SA)$ entries, so the total space usage is $O(SA)$.
\end{proof}

\begin{proof}[Proof of Corollary~\ref{cor:main-unichain}]
We work under the same good event as above.
The sample bound follows from the fact that $\Kerr \leq \Kdev$ by Lemma~\ref{lem:stability}.
Let $q_{c}^{\star}$ be any Bellman solution for the shaped reward. Then the reward-uniform unichain sharpness Lemma \ref{lem:stability}, combined with~\eqref{eq:shaped-comparator} from Lemma~\ref{lem:shaped-comparator} as well as with~\eqref{eq:correction-residual} from Lemma~\ref{lem:correction-planning}, yields that
\begin{equation*}
 \spannorm{\qout - q_{c}^{\star}} \leq \frac{\Kdev\varepsilon}{4}
 \qquad
 \text{and}
 \qquad
 \spannorm{\bar{q} - q_{c}^{\star}} \leq \frac{\Kdev\varepsilon}{64}.
\end{equation*}
The coarse-planning displacement bound from~\eqref{eq:reference-span-cost} and Lemma \ref{lem:solution-span-bound} give
\begin{equation*}
 \Bhat = 1 + \spannorm{v}
 \leq 1 + 4\spannorm{q^{\star}}
 \leq 1 + 4\Kerr
 \leq 5\Kdev.
\end{equation*}
Also $q^{\dagger}$ in Lemma~\ref{lem:shaped-comparator} is equal to $q^{\star}$ modulo a constant and $\widehat{q} = \qout + \ext v$. Combining these bounds with~\eqref{eq:b-bound}, we obtain
\begin{align*}
 \spannorm{\widehat{q} - q^{\star}} 
 & = \spannorm{\qout + \ext v - q^{\dagger}} \\
 & \leq \spannorm{\qout - q^\star_c} + \spannorm{q^\star_c - \bar q} + \spannorm{\bar q + \ext v - q^\dagger}\\
 &\leq \frac{\Kdev\varepsilon}{4}
      + \frac{\Kdev\varepsilon}{64}
      + \frac{5\Kdev\varepsilon}{32}
 = \frac{27\Kdev\varepsilon}{64}
 \leq \Kdev\varepsilon.
\end{align*}
Finally, span nonexpansiveness of $\Mop$ gives the state-bias guarantee.
\end{proof}

\section{Conclusion}
In this work we showed that the Bellman sharpness condition is satisfied under many different structural conditions, and used it to develop the first model-free algorithm for average-reward policy learning that is minimax-optimal in the well-studied uniformly mixing setting. We also showed that the Bellman sharpness condition leads to linear convergence rates with exact Bellman evaluations, with a restarted Halpern iteration yielding the strongest theoretical guarantee.
We believe that the Bellman sharpness property may be more broadly useful for the development of efficient RL algorithms.

\section*{Acknowledgments}
M.\ Zurek and Y.\ Chen acknowledge support by National Science Foundation grants CCF-2233152 and DMS-2023239, by a Cisco Systems Fellowship, and by a Vilas Associates Award.

\section*{AI Use Statement}

The authors initially formulated the main algorithm and analysis for the multistep contraction special case. GPT-6 Astra assisted in identifying the Bellman sharpness inequality for uniformly mixing MDPs; the authors then formulated this property abstractly, identified other settings where it holds, and generalized the main Algorithm \ref{alg:main} and its analysis to use it as an abstract input.
AI assistance was also used to check arguments and to optimize or simplify some intermediate steps, notably identifying Lemma \ref{lem:wc_bellman_bias_span_bd} as a useful intermediate step for the proof of Proposition \ref{prop:global-error-bound}.
In all such cases the authors checked and rewrote the arguments. The authors take full responsibility for the contents of the manuscript.

\bibliographystyle{plainnat}
\bibliography{references}

\appendix

\section{Deviation matrices and unichain sharpness}\label{app:deviation}

\subsection{Finite-chain identities}\label{app:identities}

Here we collect some properties of the limiting and deviation matrices defined in Section~\ref{sec:setting}.

For every stationary policy $\pi$, the limiting matrix $\Pinf_{\pi}$ exists, is row-stochastic, and satisfies $P_{\pi}\Pinf_{\pi} = \Pinf_{\pi}P_{\pi} = \Pinf_{\pi} $ and $(\Pinf_{\pi})^{2} = \Pinf_{\pi}.$
Also, $I - P_{\pi} + \Pinf_{\pi}$ is invertible, and the deviation matrix $D_{\pi}$ defined in~\eqref{eq:deviation-definition} satisfies
\begin{align}
 D_{\pi}(I - P_{\pi}) = (I - P_{\pi})D_{\pi} = I - \Pinf_{\pi}, \qquad
 D_{\pi}\Pinf_{\pi} = \Pinf_{\pi}D_{\pi} = 0, \qquad D_{\pi}\one = \zero. \label{eq:deviation-identities}
\end{align}
See \citet[Appendix A]{puterman_markov_1994}.
The state-action limiting matrix can be recovered from the state limiting matrix as $\Pinf^{\pi} = P \Pinf_{\pi}\Pi_{\pi}.$ Combining with $P_\pi = \Pi_\pi P, P^\pi = P \Pi_\pi$, and $\Pi_\pi \ext = I$, this implies that $P^\pi \Pinf^\pi = \Pinf^\pi = \Pinf^\pi P^\pi$, $(\Pinf^\pi)^2 = \Pinf^\pi$, $\Pinf^\pi P = \Pinf^\pi \ext$, and $\Pi_\pi \Pinf^\pi = \Pinf_\pi \Pi_\pi$. We also have $\rho^\pi_f = \Pi_\pi \Pinf^\pi f$ for any reward function $f : \S \times \A \to \R$. 

We also define the state-action deviation matrix $D^{\pi}$ by
\begin{equation*}
 D^{\pi}
 = (I - P^{\pi} + \Pinf^{\pi})^{-1} - \Pinf^{\pi}
 = I + P D_{\pi}\Pi_{\pi} - \Pinf^{\pi},
\end{equation*}
where the second equality is given by $(I + P D_{\pi}\Pi_{\pi})(I - P^{\pi} + \Pinf^{\pi}) = I$, which follows from the identities above.
In particular, this second expression combined with the above identities implies
\begin{equation*}
 D^{\pi}(I - P^{\pi}) = I - \Pinf^{\pi}
 \qquad \text{and} \qquad D^{\pi}\one = \zero.
\end{equation*}

\subsection{Comparison with deterministic policies}\label{app:deterministic-deviation}

\begin{lemma}\label{lem:deterministic-deviation}
In a finite unichain MDP, for any stationary randomized policy $\pi \in \PiSR$ and state function $f \in \R^{S}$ we have
\begin{equation}
 \spannorm{D_{\pi} f}
 \leq \max_{\sigma \in \PiSD} \spannorm{D_{\sigma} f}.
 \label{eq:deterministic-deviation-span}
\end{equation}
Consequently,
\begin{equation}
 \max_{\pi \in \PiSD} \infinfnorm{D_{\pi}}
 \leq \Dstar
 \leq 2 \max_{\pi \in \PiSD} \infinfnorm{D_{\pi}}.
 \label{eq:deterministic-deviation-comparison}
\end{equation}
\end{lemma}

\begin{proof}
For any $\bar \pi \in \PiSR$, $\gamma \in (0,1)$, and reward function $b \in \R^{SA}$, define the discounted value function $V^{\bar\pi}_{\gamma,b} =(I - \gamma P_{\bar\pi})^{-1} b_{\bar\pi} \in \R^S$. By \citet[Corollary 1]{dadashi_value_2019}, we have
\begin{equation*}
    \{V^{\bar\pi}_{\gamma, b} : \bar \pi \in \PiSR\} \subseteq \conv \{V^{\bar\pi}_{\gamma, b} : \bar \pi \in \PiSD\}
\end{equation*}
where $\conv$ denotes the convex hull of a set. 
Now letting $\pi \in \PiSR$ be a stationary randomized policy and letting $b = \ext f$ so that $b_\pi = f$, the convexity of the span seminorm and the above set inclusion imply that
\begin{equation}
    \spannorm{V_{\gamma, b}^\pi} \leq \max_{\bar \pi \in \PiSD} \spannorm{V_{\gamma, b}^{\bar \pi}}. \label{eq:deterministic-deviation-lem-1}
\end{equation}
Next, since the MDP is unichain, by the standard Laurent series \citep[Corollary 8.2.4]{puterman_markov_1994} we have for any $\bar \pi \in \PiSR$ that
\begin{align*}
    V^{\bar \pi }_{\gamma, b} &= \frac{1}{1-\gamma}d_{\bar \pi}b_{\bar \pi } \one + D_{\bar \pi} b_{\bar \pi } + o(1) \\
    &= \frac{1}{1-\gamma}d_{\bar \pi}f \one + D_{\bar \pi} f + o(1)
\end{align*}
as $\gamma \uparrow 1$. Since the leading term is constant across states, this formula implies that
\begin{equation*}
    \spannorm{D_{\bar\pi} f}  = \lim_{\gamma \uparrow 1}\spannorm{V^{\bar \pi }_{\gamma, b}}.
\end{equation*}
Combining with~\eqref{eq:deterministic-deviation-lem-1} we obtain
\begin{equation*}
    \spannorm{D_\pi f} = \lim_{\gamma \uparrow 1}\spannorm{V^{ \pi }_{\gamma, b}} \leq \lim_{\gamma \uparrow 1} \max_{\bar \pi \in \PiSD}  \spannorm{V^{\bar \pi }_{\gamma, b}} = \max_{\bar \pi \in \PiSD} \lim_{\gamma \uparrow 1} \spannorm{V^{\bar \pi }_{\gamma, b}} = \max_{\bar \pi \in \PiSD} \spannorm{D_{\bar \pi} f}.
\end{equation*}
This completes the proof of~\eqref{eq:deterministic-deviation-span}.

Next we show~\eqref{eq:deterministic-deviation-comparison}.
The first inequality is immediate. For the second direction, let $f \in \R^S$ and $\pi \in \PiSR$ be arbitrary. Since $\Pinf_\pi D_\pi f = \zero$ and $\Pinf_\pi$ is row-stochastic, $D_\pi f$ must contain one entry that is nonnegative and one entry that is nonpositive. This implies $\infnorm{D_\pi f} \leq \spannorm{D_\pi f} $. Therefore
\begin{equation*}
    \infnorm{D_\pi f} \leq \spannorm{D_\pi f} \leq \max_{\bar \pi  \in \PiSD} \spannorm{D_{\bar \pi} f} \leq \max_{\bar \pi  \in \PiSD} 2\infnorm{D_{\bar \pi} f}
\end{equation*}
using that $\spannorm{\cdot} \leq 2\infnorm{\cdot}$ in the final inequality.
\end{proof}

\subsection{Comparison with mixing times}\label{app:mixing-comparison}

\begin{proof}[Proof of Lemma~\ref{lem:mixing-deviation}]
For any $\pi \in \PiSR$, by \citet[Lemma B.3]{wu_lyapunovbased_2026} applied with $P_\pi$ we have $\infinfnorm{D_\pi} \leq 3 t_{\mathrm{mix}}(\pi) \leq 3 \tunif$.
Taking the supremum over all $\pi \in \PiSR$ we have $\Dstar \leq 3 \tunif$. Then since $\tunif \geq 1$ we have $\Kdev \leq 1 + 3\tunif \leq 4 \tunif$.
\end{proof}

\subsection{Unichain sharpness}\label{app:poisson}

\begin{lemma}
\label{lem:deviation-span-op-norm}
    For any $y \in \R^{S}$ and $\pi \in \PiSR$,
    \begin{equation*}
        \spannorm{D_{\pi} y} \leq \infinfnorm{D_{\pi}} \spannorm{y}.
    \end{equation*}
\end{lemma}
\begin{proof}
    Setting $a = (\max y + \min y) / 2$, we have
\begin{equation*}
 \spannorm{D_{\pi} y}
 = \spannorm{D_{\pi} (y - a \one)}
 \leq 2 \infnorm{D_{\pi}(y - a \one)}
 \leq \infinfnorm{D_{\pi}} \spannorm{y}
\end{equation*}
by using that $D_\pi \one = \zero$.
\end{proof}

\begin{proof}[Proof of Lemma~\ref{lem:stability}]
By Lemma~\ref{lem:bellman-linearization}, there exists a stationary randomized policy $\pi$ such that
\begin{equation*}
    \Qop_f q_f^\star - \Qop_f q = P^\pi (q_f^\star - q).
\end{equation*}
Therefore, also using the Bellman equation $\Qop_f(q_f^\star)  = q_f^\star + \ext \rho^\star_f$, we have
\begin{align*}
    q_f^\star - q &= \Qop_f(q_f^\star) - \ext \rho^\star_f - \Qop_f(q) + \Qop_f(q) - q \\
    &=P^\pi (q_f^\star - q) - \ext \rho^\star_f + \Qop_f(q) - q.
\end{align*}
Rearranging yields
\begin{align*}
    &(I - P^\pi) (q_f^\star - q) = \Qop_f(q) - q - \ext \rho^\star_f \\
    \implies & (I - \Pinf^\pi) (q_f^\star - q) = D^\pi \left(\Qop_f(q) - q - \ext \rho^\star_f \right)
\end{align*}
where the second line follows after left-multiplying by $D^\pi$. Now we take $\spannorm{\cdot}$ of both sides.
By unichainedness, $\Pinf^\pi = \one d_\pi \Pi_\pi$, so $\Pinf^\pi (q_f^\star - q)$ is a multiple of $\one$ and thus
\[
\spannorm{(I - \Pinf^\pi) (q_f^\star - q)} = \spannorm{q_f^\star - q}.
\]
From Lemma \ref{lem:deviation-span-op-norm}, we have for any $y \in \R^S$ that $\spannorm{D_\pi y} \leq \infinfnorm{D_\pi} \spannorm{y} \leq \Dstar \spannorm{y}$.
Then using this fact and also the identity $D^\pi = I + P D_\pi \Pi_\pi - \Pinf^\pi$, we have for any $z \in \R^{SA}$ that
\begin{align*}
    \spannorm{D^\pi z} &= \spannorm{z + P D_\pi \Pi_\pi z} \leq \spannorm{z} + \spannorm{P D_\pi \Pi_\pi z} \leq \spannorm{z} + \spannorm{ D_\pi \Pi_\pi z} \\
    & \leq \spannorm{z} + \Dstar \spannorm{  \Pi_\pi z} \leq \spannorm{z} + \Dstar \spannorm{   z} = (1+ \Dstar)\spannorm{z}
\end{align*}
since $P$ and $\Pi_\pi$ are row-stochastic and thus span-nonexpansive. Finally applying this with $z = \Qop_f(q) - q - \ext \rho^\star_f$, we have obtained that
\begin{equation*}
    \spannorm{q_f^\star - q} \!= \spannorm{(I - \Pinf^\pi) (q_f^\star - q)} \!= \spannorm{D^\pi \!\left(\Qop_f(q) - q - \ext \rho^\star_f \right)} \!\leq (1+ \Dstar) \spannorm{\Qop_f(q) - q}
\end{equation*}
(since $\spannorm{\ext \rho^\star_f} =0 $) as desired.
Thus $\Kdev$ (which is $\geq 1$) is an admissible constant for the definition of $\Kerr$, so $\Kerr \leq \Kdev$.
\end{proof}

\section{Bellman sharpness in weakly communicating MDPs}
\label{app:global-error-bound}
In this appendix we prove Proposition \ref{prop:global-error-bound} that $\Kerr < \infty$ in any fixed weakly communicating MDP. We actually show a quantitative bound on $\Kerr$, Proposition \ref{prop:global-error-bound_quantitative}, from which Proposition \ref{prop:global-error-bound} follows immediately. We refer to \citet[Proposition 1]{kar_o1_2026} for a bound with different quantitative parameters.

Throughout this appendix we assume that the MDP is weakly communicating.
Because the Bellman solutions are generally non-unique even modulo constants in this setting, we will make use of the following operators to help with constructing solutions.
These operators appear within \citet{schweitzer_functional_1978}.

For any $v \in \R^S$ and $\pi \in \PiSR$, define the affine operator $\sch_\pi : \R^S \to \R^S$ by
\begin{equation*}
    \sch_\pi(v) = D_\pi r_\pi + \Pinf_\pi v.
\end{equation*}
Also we define $\sch : \R^S \to \R^S$ by
\begin{equation*}
    \sch(v)(s) = \max_{\pi \in \PiSD: \rho^\pi = \rho^\star} \sch_\pi(v)(s).
\end{equation*}

The following lemma collects some of their key properties. The first part shows that $\sch_\pi$ constructs a solution to the fixed-policy Poisson/Bellman equation that has normalization matching that of its input $v$.
The second part shows that $\sch$ constructs Bellman solutions, and that a single stationary deterministic gain-optimal policy achieves the maximum simultaneously in all states.
\begin{lemma}
\label{lem:sch_op_properties}
Let $\pi \in \PiSR$ and $v \in \R^S$. Then
\begin{enumerate}
    \item $r_\pi + P_\pi \sch_\pi(v) = \rho^\pi + \sch_\pi(v)$ and $\Pinf_\pi \sch_\pi(v) = \Pinf_\pi v$.
    \item $\Top (\sch(v)) = \sch(v) + \rho^\star$ and there exists some gain-optimal $\pi^\star \in \PiSD$ such that $\sch_{\pi^\star} (v)= \sch(v)$.
    \item $v$ is a state-Bellman solution if and only if $\sch(v) = v$.
\end{enumerate}
\end{lemma}
\begin{proof}
The third part is equivalent to \citet[Theorem 4(c)]{schweitzer_functional_1978}.

For the first part, we calculate that
\begin{align*}
    r_\pi  + P_\pi \sch_\pi(v)
    &= r_\pi  + P_\pi(D_\pi r_\pi + \Pinf_\pi v) \\
    &= (I + P_\pi D_\pi) r_\pi + \Pinf_\pi v\\
    &=(I + D_\pi + \Pinf_\pi - I) r_\pi + \Pinf_\pi v \\
    &= (D_\pi r_\pi + \Pinf_\pi v)  + \rho^\pi
\end{align*}
since $(P_\pi - I)D_\pi = \Pinf_\pi - I$.
Also
\begin{align*}
    \Pinf_\pi \sch_\pi(v) = \Pinf_\pi (D_\pi r_\pi + \Pinf_\pi v) = \Pinf_\pi  \Pinf_\pi v = \Pinf_\pi v.
\end{align*}

Now we show the second part. Define a reshaped reward function $\bar r = r + Pv - \ext v - \ext \rho^\star$. It is immediate to check that for any policy $\pi \in \PiSR$, we have $\rho_{\bar r}^\pi = \Pinf_\pi \bar{r}_\pi = \rho^\pi_r - \rho^\star$, so the reshaped MDP $(\S, \A, P, \bar r)$ has exactly the same set of gain-optimal policies and its optimal gain is $\zero$.
Then by applying \citet[Theorem 3.1(b)]{schweitzer_functional_1978} to the reshaped MDP, we obtain that $w^\star \in \R^S$ defined as
\begin{equation}
    w^\star(s) := \max_{\pi \in \PiSD : \rho_{\bar r}^\pi = \rho_{\bar r}^\star} (D_\pi + \Pinf_\pi)  (\bar r_\pi - \rho^\star_{\bar r}) (s)\label{eq:sf_fact_wstar}
\end{equation}
satisfies the state-Bellman equation for the reshaped reward MDP $\Top_{\bar r}(w^\star) = \rho^\star_{\bar r} + w^\star$, and furthermore that there exists some $\pi^\star \in \PiSD$ that is gain-optimal in the reshaped MDP such that~\eqref{eq:sf_fact_wstar} is satisfied for all states simultaneously.
Now we calculate that
\begin{align}
    w^\star = \max_{\pi \in \PiSD : \rho_{\bar r}^\pi = \rho_{\bar r}^\star} (D_\pi + \Pinf_\pi)  (\bar r_\pi - \rho^\star_{\bar r})
    &= \max_{\pi \in \PiSD : \rho_{ r}^\pi = \rho_{ r}^\star} (D_\pi + \Pinf_\pi) \bar r_\pi \nonumber\\
    &= \max_{\pi \in \PiSD : \rho_{ r}^\pi = \rho_{ r}^\star} (D_\pi + \Pinf_\pi) (r_\pi + P_\pi v - v - \rho^\star) \nonumber\\
    &= \max_{\pi \in \PiSD : \rho_{ r}^\pi = \rho_{ r}^\star} D_\pi r_\pi + \Pinf_\pi v - v + \rho^\pi_r + \Pinf_\pi v - \Pinf_\pi v - \rho^\star \nonumber\\
    &=\max_{\pi \in \PiSD : \rho_{ r}^\pi = \rho_{ r}^\star} D_\pi r_\pi + \Pinf_\pi v - v = \sch(v) - v \label{eq:sf_fact_wstar_2}
\end{align}
where we simplified using that $\rho^\star_{\bar r} = \zero$ and that the sets of gain-optimal policies are identical, both due to the calculation above, as well as that $D_\pi (P_\pi - I) = \Pinf_\pi - I$.
(See \citet[Appendix A]{puterman_markov_1994} for the relationship between the fundamental matrix used in \citet{schweitzer_functional_1978} and the deviation matrix $D_\pi$.)
Using this fact we can calculate
\begin{align*}
    \Top_r(\sch(v)) &= \Mop(r + P \sch(v)) = \Mop(r + P w^\star + Pv) \\
    &= \Mop(\bar r + P w^\star + \ext v + \ext \rho^\star) \\
    &= \Mop(\bar r + P w^\star) + v + \rho^\star \\
    &= w^\star + v + \rho^\star = \sch(v) + \rho^\star
\end{align*}
so $\sch(v)$ satisfies the Bellman equation of the original MDP. Also using the fact that there exists a gain-optimal $\pi^\star \in \PiSD$ (in the reshaped MDP, and thus also for the original MDP by the above reasoning) such that~\eqref{eq:sf_fact_wstar} holds with equality for all states simultaneously, carrying it through the calculations of~\eqref{eq:sf_fact_wstar_2} yields that
\begin{equation*}
    w^\star = D_{\pi^\star} r_{\pi^\star} + \Pinf_{\pi^\star} v - v = \sch(v) - v,
\end{equation*}
so after canceling $v$ we have that
\begin{equation*}
    \sch_{\pi^\star}(v) = D_{\pi^\star} r_{\pi^\star} + \Pinf_{\pi^\star} v = \sch(v).
\end{equation*}
\end{proof}

The next two lemmas give useful perturbation bounds for when $\sch_\pi$ is used to construct Bellman solutions.
\begin{lemma}
\label{lem:sch_fixed_pol_pert_bound}
    For any $v \in \R^S$ and $\pi \in \PiSR$,
    \begin{equation*}
        \spannorm{\sch_\pi(v) - v} \leq \infinfnorm{D_\pi} \spannorm{r_\pi + P_\pi v - v}.
    \end{equation*}
\end{lemma}
\begin{proof}
Using the definition of $\sch_\pi$ and the fact that $D_\pi (I - P_\pi) = I - \Pinf_\pi$, 
\begin{align*}
    \sch_\pi(v) - v &= D_\pi r_\pi + \Pinf_\pi v - v = D_\pi r_\pi + (\Pinf_\pi -I )v \\
    &=D_\pi r_\pi + D_\pi (P_\pi - I) v \\
    &= D_\pi \left( r_\pi + P_\pi v - v \right).
\end{align*}
Then by Lemma \ref{lem:deviation-span-op-norm} we obtain
\begin{equation*}
    \spannorm{\sch_\pi(v) - v} \leq \infinfnorm{D_\pi} \spannorm{r_\pi + P_\pi v - v}.
\end{equation*}
\end{proof}

\begin{lemma}
\label{lem:sch_greedy_pol_pert_bound}
For any $q \in \R^{SA}$, let $\pi_q$ be greedy with respect to $q$. Then letting $v_q = \Mop q = \Pi_{\pi_q} q$, we have
\begin{equation*}
    \spannorm{r + P \sch_{\pi_q}(v_q) - q} \leq (1 + \infinfnorm{D_{\pi_q}}) \spannorm{\Qop q - q}.
\end{equation*}
\end{lemma}
\begin{proof}
By the above Lemma \ref{lem:sch_fixed_pol_pert_bound} we have that
\begin{align*}
    \spannorm{\sch_{\pi_q}(v_q) - v_q} &\leq \infinfnorm{D_{\pi_q}} \spannorm{r_{\pi_q} + P_{\pi_q} v_q - v_q} \\
    &= \infinfnorm{D_{\pi_q}} \spannorm{\Pi_{\pi_q}(r + P \Mop q - q)} \\
    & \leq \infinfnorm{D_{\pi_q}} \spannorm{\Qop q - q}
\end{align*}
since $\Pi_{\pi_q}$ is span-nonexpansive.
Therefore
\begin{align*}
    \spannorm{r + P \sch_{\pi_q}(v_q) - q} &\leq \spannorm{r + P v_q - q} + \spannorm{P(\sch_{\pi_q}(v_q) - v_q) } \\
    & \leq \spannorm{r + P v_q - q} + \spannorm{\sch_{\pi_q}(v_q) - v_q }\\
    &\leq  (1 + \infinfnorm{D_{\pi_q}}) \spannorm{\Qop q - q}.
\end{align*}
\end{proof}

Now we prove the key part of Proposition~\ref{prop:global-error-bound_quantitative}, which is a ``local'' sharpness bound that only holds for $q$ that have gain-optimal greedy policies. The proof constructs a Bellman (value) solution in two steps, by using $\sch_{\pi_q}$ to find a Poisson solution for the greedy policy, and then applying $\sch$ to find a solution of the Bellman optimality equation. (Note that while $\pi_q$ is gain-optimal, this does not guarantee that $\sch_{\pi_q}(v_q)$ is a Bellman solution, which is why the second step is needed.)
\begin{lemma}
\label{lem:local_sharpness_wc}
    Suppose that $q \in \R^{SA}$, let $\pi_q \in \PiSD$ be greedy with respect to $q$, and suppose that $\pi_q$ is gain-optimal. 
    Also let $\Ddetmax = \max_{\pi \in \PiSD} \infinfnorm{D_\pi}$. Then there exists $\tilde{q}^\star \in \Sol_r$ such that
    \begin{equation}
        \spannorm{\tilde{q}^\star - q} \leq (1 + 3\Ddetmax/2)\spannorm{\Qop q - q}.
    \end{equation}
\end{lemma}
\begin{proof}
Define $v_q = \Mop q$, and note by greediness of $\pi_q$ we have $v_q = \Pi_{\pi_q} q$.
Also define
\begin{equation*}
    h^{\pi_q} = \sch_{\pi_q}(v_q) = D_{\pi_q} r_{\pi_q} + \Pinf_{\pi_q}v_q
\end{equation*}
and
\begin{equation*}
    \hs = \sch(h^{\pi_q}).
\end{equation*}

First, from Lemma \ref{lem:sch_fixed_pol_pert_bound}, we have that
\begin{align}
    \spannorm{h^{\pi_q} - v_q} &= \spannorm{\sch_{\pi_q}(v_q) - v_q} \leq \infinfnorm{D_{\pi_q}} \spannorm{r_{\pi_q} + P_{\pi_q} v_q - v_q} \nonumber \\
    & = \infinfnorm{D_{\pi_q}} \spannorm{\Pi_{\pi_q}(r + P \Mop q - q)} \leq \infinfnorm{D_{\pi_q}} \spannorm{\Qop q - q} \label{eq:hpiq_vq_sp_bd}
\end{align}
by span-nonexpansiveness of $\Pi_{\pi_q}$.

Next we relate $v_q$ to $\hs$.
Using the fact that $\pi_q$ is gain-optimal in the inequality below, we have
\begin{align}
    \hs = \sch(h^{\pi_q}) &\geq \sch_{\pi_q}(h^{\pi_q}) = D_{\pi_q} r_{\pi_q} + \Pinf_{\pi_q} h^{\pi_q} \nonumber\\
    &= D_{\pi_q} r_{\pi_q} + \Pinf_{\pi_q} \left( D_{\pi_q} r_{\pi_q} + \Pinf_{\pi_q}v_q \right) \nonumber\\
    &= D_{\pi_q} r_{\pi_q} + \Pinf_{\pi_q}v_q = h^{\pi_q} \label{eq:hs_vs_hpiq}
\end{align}
using that $\Pinf_{\pi_q} D_{\pi_q}$ is zero and $\Pinf_{\pi_q} \Pinf_{\pi_q}= \Pinf_{\pi_q}$.
Therefore we have one direction, that
\begin{equation}
    \hs - v_q \geq h^{\pi_q} - v_q \geq \min_s (h^{\pi_q} - v_q)(s)\one. \label{eq:hs_vq_lb}
\end{equation}

By Lemma \ref{lem:sch_op_properties}, there exists $\pi \in \PiSD$ such that $\pi$ is gain-optimal and $\hs = \sch_{\pi}(h^{\pi_q})$. Therefore
\begin{equation}
    \Pinf_\pi \hs = \Pinf_\pi \sch_{\pi}(h^{\pi_q}) = \Pinf_\pi \left(D_{\pi} r_\pi + \Pinf_\pi h^{\pi_q} \right) = \Pinf_\pi h^{\pi_q}.
\end{equation}
Combining this with the above fact~\eqref{eq:hs_vs_hpiq} that $\hs \geq h^{\pi_q}$, we must have that $\hs(s) = h^{\pi_q}(s)$ for all $s$ that are recurrent under $\pi$.

Because $\hs$ satisfies the fixed-policy Bellman/Poisson equation with policy $\pi$ by Lemma \ref{lem:sch_op_properties},
\begin{align*}
    \hs - v_q &= r_\pi + P_\pi \hs - \rho^\star - v_q 
    = P_\pi (\hs - v_q) + r_\pi + P_\pi v_q - \rho^\star - v_q \\
    & \leq P_\pi (\hs - v_q) + r_\pi + P_\pi v_q - \rho^\star - \Pi_\pi q \\
    & \leq P_\pi (\hs - v_q) + \max_{sa} \left(r + Pv_q -q - \ext \rho^\star \right)(s,a)\one \\
    & \leq P_\pi (\hs - v_q) + \spannorm{r + P \Mop q - q} \one
\end{align*}
where the final inequality used that $\rho^\star \geq \min_{sa} (r + P \Mop q - q)(s,a) \one$ from Lemma \ref{lem:certificate}.
Also since we established that $\hs$ and $h^{\pi_q}$ are equal on the states that are recurrent under $\pi$, for any $s$ that is recurrent under $\pi$ we have $\hs(s) - v_q(s) \leq \max_{s'} (h^{\pi_q} -v_q)(s')$.
Therefore applying Lemma \ref{lem:deviation-lyapunov-bd}, we obtain that
\begin{equation*}
    \hs - v_q \leq \left(\max_{s'} (h^{\pi_q} -v_q)(s') + \frac{\infinfnorm{D_\pi}}{2} \spannorm{\Qop q - q}\right) \one.
\end{equation*}
Combining this with the lower bound~\eqref{eq:hs_vq_lb}, we have
\begin{equation*}
    \min_{s'} (h^{\pi_q} -v_q)(s')\one \leq  \hs - v_q \leq \left(\max_{s'} (h^{\pi_q} -v_q)(s') + \frac{\infinfnorm{D_\pi}}{2} \spannorm{\Qop q - q}\right) \one,
\end{equation*}
which implies
\begin{align*}
    \spannorm{\hs - v_q} &\leq \spannorm{h^{\pi_q} -v_q} + \frac{\infinfnorm{D_\pi}}{2} \spannorm{\Qop q - q} \\
    & \leq \left(\infinfnorm{D_{\pi_q}} + \infinfnorm{D_\pi}/2 \right)\spannorm{\Qop q - q}
\end{align*}
using~\eqref{eq:hpiq_vq_sp_bd}.

Finally, using similar steps as to the proof of Lemma \ref{lem:value-state-action-sharpness-equiv}, letting $\tilde{q}^\star = r + P \hs$, $\tilde{q}^\star$ is a Bellman solution because
\begin{equation*}
    \Qop \tilde{q}^\star = r + P \Mop \tilde{q}^\star = r + P \Mop (r + P \hs) = r + P(\rho^\star + \hs)= (r + P \hs) + \ext \rho^\star
\end{equation*}
(since $P \rho^\star = \ext \rho^\star$), and thus
we have
\begin{align*}
    \spannorm{\tilde{q}^\star - q} &= \spannorm{r + P \hs - (r + P  v_q) + (r + P  v_q) - q} \\
    &\leq \spannorm{P (\hs - v_q)} + \spannorm{r + P  \Mop q - q} \\
    & \leq \spannorm{\hs - v_q} + \spannorm{\Qop q - q} \\
    & \leq \left(1 + \infinfnorm{D_{\pi_q}} + \infinfnorm{D_\pi}/2 \right)\spannorm{\Qop q - q}.
\end{align*}
Finally we take the maximum over all deterministic gain-optimal policies, which includes $\pi$ and $\pi_q$.
\end{proof}

\begin{lemma}
\label{lem:deviation-lyapunov-bd}
Fix $\pi \in \PiSR$ and $\delta \geq 0$. Suppose that for all states $s$ that are transient under $\pi$, we have
\begin{equation*}
    x(s) \leq \delta_s^\top P_\pi x + \delta,
\end{equation*}
and for all states $s$ that are recurrent under $\pi$, we have
\begin{equation*}
    x(s) \leq \varepsilon.
\end{equation*}
Then
\begin{equation*}
    x \leq \left(\varepsilon + \frac{\infinfnorm{D_\pi}}{2}\delta\right)\one.
\end{equation*}
\end{lemma}
\begin{proof}
Reordering the states without loss of generality, write
\begin{equation*}
    P_\pi = \begin{bmatrix}
        Q_{RR} & 0 \\
        Q_{TR} & Q_{TT}
    \end{bmatrix}
\end{equation*}
where $Q_{RR}$ is the transition matrix within recurrent states under $P_\pi$, $Q_{TT}$ is the substochastic matrix of transitions between transient states, and $Q_{TR}$ contains transitions from transient to recurrent states.
Also write $x_R, x_T$ for the entries of $x$ that are recurrent and transient, respectively. Then the assumption gives that
\begin{equation*}
    x_T \leq Q_{TT} x_T + Q_{TR} x_R + \delta \one. 
\end{equation*}
After rearranging we obtain that
\begin{equation}
    x_T \leq (I - Q_{TT})^{-1}Q_{TR} x_R + \delta (I - Q_{TT})^{-1} \one. \label{eq:deviation-lyapunov-bd_1}
\end{equation}
It is well-known that $(I - Q_{TT})^{-1}Q_{TR}$ is row-stochastic, so since the assumptions immediately imply $x_R \leq \varepsilon \one$, we have $(I - Q_{TT})^{-1}Q_{TR} x_R \leq \varepsilon \one$.

Also write $D_{TT}$ for the square submatrix of $D_\pi$ corresponding to transient states. Since $\Pinf_\pi$ is not supported on transient states, the fact that $D_\pi(I - P_\pi) = I - \Pinf_\pi$ specialized to the transient block implies that $D_{TT} - D_{TT} Q_{TT} = I$, and thus
\begin{equation*}
    D_{TT} = (I - Q_{TT})^{-1}.
\end{equation*}
This inverse exists because $Q_{TT}$ is the transient block and has spectral radius $< 1$, and we also have that elementwise $(I - Q_{TT})^{-1} \geq 0$. 
Hence for any $s$ which is transient, letting $\S_T$ denote the set of transient states, we have
\begin{equation*}
    \sum_{s' \in \S_T} (D_\pi)_{ss'} \leq \sum_{s' : (D_\pi)_{ss'} > 0}  (D_\pi)_{ss'} = \frac{1}{2} \sum_{s' \in \S} |(D_\pi)_{ss'}| \leq \infinfnorm{D_\pi}/2
\end{equation*}
where the equality step is because $D_\pi \one = \zero$.
Combining these bounds with~\eqref{eq:deviation-lyapunov-bd_1} we have that $x_T \leq (\varepsilon + \infinfnorm{D_\pi}\delta/2)\one$. Since $x_R \leq \varepsilon \one$ this concludes the proof.
\end{proof}

\begin{lemma}
\label{lem:wc_bellman_bias_span_bd}
Fix a reward $f \in \R^{SA}$ and suppose that $h_f^\star \in \R^S$ satisfies the Bellman equation $h_f^\star + \rho_f^\star = \Top_f(h_f^\star)$. If the MDP $(\S, \A, P, f)$ is weakly communicating, then
\begin{equation*}
    \spannorm{h_f^\star} \leq \Ddetmax \spannorm{f}.
\end{equation*}
\end{lemma}
\begin{proof}
Letting $\pi$ be a greedy policy with respect to $f + P h_f^\star$, we have $h_f^\star + \rho_f^\star = f_\pi + P_\pi h_f^\star$,
and then by rearranging and multiplying by $D_\pi$ we obtain
\begin{equation*}
    h_f^\star = D_{\pi} f_\pi + \Pinf_\pi h_f^\star.
\end{equation*}
Letting $a = \frac{\min_s f_\pi(s) + \max_s f_\pi(s)}{2}$ and since $D_\pi \one = \zero$,
\begin{equation}
    \infnorm{D_{\pi} f_\pi} = \infnorm{D_{\pi} (f_\pi-a\one)} \leq \infinfnorm{D_\pi} \infnorm{f_\pi-a\one} = \infinfnorm{D_\pi} \spannorm{f_\pi}/2. \label{eq:bias_span_simple_norm_bound}
\end{equation}
Thus we can upper-bound
\begin{equation*}
    h_f^\star \leq \infinfnorm{D_\pi} \spannorm{f_\pi}/2 \one + \max_s \delta_s^\top \Pinf_\pi h_f^\star \one.
\end{equation*}
Let $\mathcal{C} \subseteq \S$ be some recurrent class which achieves the maximum $\max_s \delta_s^\top \Pinf_\pi h_f^\star$, that is, $s' \in \mathcal{C}$ and $\delta_{s'}^\top \Pinf_\pi h_f^\star = \max_s \delta_s^\top \Pinf_\pi h_f^\star$.
Let $\pi'$ be a deterministic policy that agrees with $\pi$ on $\mathcal{C}$, and choose the remaining actions of $\pi'$ so that from any $s \not \in \mathcal{C}$, $\pi'$ reaches $\mathcal{C}$ almost surely starting from $s$; this is possible because the MDP is weakly communicating. In particular $\pi'$ is gain-optimal because its only recurrent class is $\mathcal{C}$ where it agrees with the gain-optimal policy $\pi$.
Now by the third and first parts of Lemma \ref{lem:sch_op_properties} (using reward $f$ versions of $\sch$ and $\sch_{\pi'}$),
\begin{align*}
    h_f^\star = \sch(h_f^\star) &\geq \sch_{\pi'}(h_f^\star) = D_{\pi'} f_{{\pi'}} + \Pinf_{\pi'} h_f^\star \\
    &= D_{\pi'} f_{{\pi'}} + \max_s \delta_s^\top \Pinf_{\pi'} h_f^\star \one \\
    &\geq  \max_s \delta_s^\top \Pinf_\pi h_f^\star \one  - \infinfnorm{D_{\pi'}} \spannorm{f_{\pi'}}/2 \one
\end{align*}
where the first inequality is because $\pi'$ is gain-optimal (and the definition of $\sch$) and the final inequality is from an analogous calculation to~\eqref{eq:bias_span_simple_norm_bound}.

Combining the lower and upper bounds on $h_f^\star$, we have that
\begin{equation*}
    -\infinfnorm{D_{\pi'}} \spannorm{f_{\pi'}}/2 \one \leq h_f^\star - \max_s \delta_s^\top \Pinf_\pi h_f^\star \one \leq \infinfnorm{D_\pi} \spannorm{f_\pi}/2\one,
\end{equation*}
and therefore
\[
\spannorm{h_f^\star} = \spannorm{h_f^\star - \max_s \delta_s^\top \Pinf_\pi h_f^\star \one} \leq \Ddetmax \spannorm{f}.
\]

\end{proof}

\begin{lemma}
\label{lem:crude_span_bound}
For any $q \in \R^{SA}$, we have
\begin{equation*}
    \spannorm{q} \leq (1+\Ddetmax) (\spannorm{r} + \spannorm{\Qop q - q}).
\end{equation*}
\end{lemma}
\begin{proof}
Note that by setting $f = r + q - \Qop q $, we have
\begin{equation*}
    \Top_f(\Mop q) = \Mop \left( (r + q - \Qop q) + P \Mop q\right) = \Mop \left( q - P \Mop q + P \Mop q \right) = \Mop q
\end{equation*}
so $\Mop q$ is a Bellman solution for $\Top_f$. Thus by Lemma \ref{lem:wc_bellman_bias_span_bd} with $f = r + q - \Qop q$, we have
\begin{equation*}
    \spannorm{\Mop q} \leq \Ddetmax \spannorm{f} = \Ddetmax \spannorm{r + q - \Qop q} \leq \Ddetmax (\spannorm{r} + \spannorm{\Qop q - q}).
\end{equation*}
Consequently
\begin{align*}
    \spannorm{q} &\leq \spannorm{r + P \Mop q - q} + \spannorm{r} + \spannorm{P \Mop q} \\
    & \leq \spannorm{\Qop q - q} + \spannorm{r} + \spannorm{\Mop q} \\
    & \leq (1+\Ddetmax) (\spannorm{r} + \spannorm{\Qop q - q}).
\end{align*}
\end{proof}

Finally, Proposition \ref{prop:global-error-bound} follows immediately from the following quantitative bound. We adopt the standard convention that $\inf \emptyset =\infty$, so if all policies are gain-optimal then $\Delta = \infty$ for $\Delta$ defined below. 
\begin{proposition}
\label{prop:global-error-bound_quantitative}
Suppose that the MDP $(\S, \A, P, r)$ is weakly communicating. 
Let
\[
\Delta = \inf_{\pi \in \PiSD : \rho^\pi \neq \rho^\star} \infnorm{\rho^\star - \rho^\pi}
\]
and recall $\Ddetmax = \max_{\pi \in \PiSD} \infinfnorm{D_\pi}$.
Then for any $q \in \R^{SA}$,
\begin{equation*}
    \dist(q, \Sol_r) \leq (1 + \Ddetmax) \left( \frac{2 \spannorm{r}}{\Delta} + \frac{3}{2} \right) \spannorm{\Qop q - q}.
\end{equation*}
\end{proposition}
\begin{proof}
We divide the proof into two cases depending on the value of $\spannorm{\Qop q - q}$ compared to $\Delta$.

First, if $\spannorm{\Qop q - q} < \Delta$, then letting $\pi_q \in \PiSD$ be the greedy policy with respect to $q$, by Lemma \ref{lem:certificate} we have
\begin{equation*}
    \infnorm{\rho^\star - \rho^{\pi_q}} \leq \spannorm{\Qop q - q} < \Delta,
\end{equation*}
and since $\pi_q$ is deterministic, by the definition of $\Delta$ this then implies that $\rho^\star = \rho^{\pi_q}$. Then since $\pi_q$ is gain-optimal, we have from Lemma \ref{lem:local_sharpness_wc} that there exists $\tilde{q}^\star \in \Sol_r$ such that
\begin{equation*}
    \spannorm{\tilde{q}^\star - q} \leq (1 + 3\Ddetmax/2)\spannorm{\Qop q - q}.
\end{equation*}

Next, if $\spannorm{\Qop q - q} \geq \Delta$, then $\spannorm{\Qop q - q}/\Delta \leq 1$ so (for the distinguished Bellman solution $q^\star$, although this argument works with any Bellman solution) we crudely have
\begin{align*}
    \spannorm{q^\star - q} &\leq \spannorm{q^\star} + \spannorm{q} \\
    &\leq (1+\Ddetmax) (\spannorm{r} + \spannorm{\Qop q^\star - q^\star}) + (1+\Ddetmax) (\spannorm{r} + \spannorm{\Qop q - q}) \\
    &= 2(1 + \Ddetmax) \spannorm{r} + (1 + \Ddetmax) \spannorm{\Qop q - q} \\
    & \leq (1 + \Ddetmax) \left( \frac{2 \spannorm{r}}{\Delta} + 1 \right)\spannorm{\Qop q - q}
\end{align*}
where we applied Lemma \ref{lem:crude_span_bound} twice. Therefore the claimed bound follows since it is larger than each of these cases.
\end{proof}

We note that the following lemma does not follow from applying Bellman sharpness to $q = \zero$ because this would only yield a bound on the Bellman solution with the smallest span (although this does work in unichain MDPs since there is only one solution modulo constants).
\begin{lemma}
\label{lem:solution-span-bound}
For every weakly communicating MDP $(\S, \A, P, r)$, for all $z \in \Sol_r$,
\begin{equation}
 \spannorm{z} \leq \Kerr \spannorm{r}. \label{eq:solution-span-bound}
\end{equation}
Consequently, for any optimal bias
$h^{\star}$ and its corresponding action bias $q^{\star}$, we have
\begin{equation}
 \spannorm{h^{\star}}
 \leq \spannorm{q^{\star}} \leq \Kerr \spannorm{r}.
 \label{eq:bias-error-bound}
\end{equation}
\end{lemma}
\begin{proof}
By Lemma \ref{lem:crude_span_bound} we have $\spannorm{q} \leq (1 + \Ddetmax)\spannorm{r}$ uniformly for all $q \in \Sol_r$, so after setting one coordinate to $0$ the set $\Sol'_r$ of Bellman solutions with this fixed coordinate is compact.
Consequently we can choose a solution $\bar q$ for which $\spannorm{\bar q} \geq \spannorm{ q} $ for all $q \in \Sol'_r$. Since fixing this coordinate does not change the span and any Bellman solution can be shifted in this way to produce an element of $\Sol'_r$, we also have that $\spannorm{\bar q} \geq \spannorm{ q} $ for all $q \in \Sol_r$.
Now we will apply Bellman sharpness to $2 \bar q$ and make two observations:
First, we must have
\begin{equation*}
    \inf_{q \in \Sol_r} \spannorm{2 \bar q - q} = \spannorm{\bar q},
\end{equation*}
that is, $\bar q$ achieves the infimum, because for any $q \in \Sol_r$ we have
\begin{equation*}
     \spannorm{2 \bar q - q} \geq \spannorm{2 \bar q} - \spannorm{q}
\end{equation*}
so if $\spannorm{q} < \spannorm{\bar q}$ then the above would be $> \spannorm{\bar q}$.

Second, we have
\begin{equation*}
    \Qop (2 \bar q) = r + P \Mop (2 \bar q) = r + 2 P \Mop \bar q = 2(r + P \Mop \bar q) -r = 2(\ext \rho^\star + \bar q) - r 
\end{equation*}
so $\spannorm{\Qop (2\bar q) - 2 \bar q} = \spannorm{r}$.

Using both these facts and Bellman sharpness applied to $2 \bar q$, we have
\begin{equation*}
    \spannorm{\bar q} = \inf_{q \in \Sol_r} \spannorm{2 \bar q - q} \leq \Kerr \spannorm{\Qop (2\bar q) - 2 \bar q} = \Kerr \spannorm{r}.
\end{equation*}
Since $\spannorm{\bar q}$ was the maximum span solution, the same bound applies to any $q \in \Sol_r$. Also since $\Mop q$ is a state-Bellman solution, we also have $\spannorm{\Mop q} \leq \spannorm{q} \leq \Kerr \spannorm{r}$.
\end{proof}

\begin{lemma}
\label{lem:solution-distance-attainment}
For any $q_0 \in \R^{SA}$, there exists some $\bar q^\star \in \Sol_r$ such that $\dist(q_0 ,\Sol_r) = \spannorm{q_0 - \bar q^\star}$.
\end{lemma}
\begin{proof}
Fix $q_0 \in \R^{SA}$.
As argued in the proof of the previous lemma, the set $\Sol_r'$ of Bellman solutions after fixing one coordinate is compact.
Then by compactness and continuity of $\spannorm{\cdot}$ (and thus $\spannorm{\cdot -  q_0}$) there exists some $\bar q^\star \in \Sol_r'$ such that
\begin{equation*}
    \dist(q_0, \Sol_r') = \spannorm{q_0 - \bar q^\star}.
\end{equation*}
Since any $q \in \Sol_r$ can be written as $q = \bar q + c_q \one$ for some $\bar q \in \Sol_r'$ and this does not change its $\spannorm{\cdot}$ distance from $q_0$, we have
\begin{equation*}
    \dist(q_0, \Sol_r) = \dist(q_0, \Sol'_r) = \spannorm{q_0 - \bar q^\star}.
\end{equation*}
\end{proof}

\section{Sharpness for an irreducible optimal policy}
\label{app:irreducible_sharpness}
For any $s \in \S$ define the hitting time of $s$ $\tau_s = \inf\{t \geq 0 : S_t = s\}$. For any policy $\pi \in \PiSR$ such that $P_\pi$ is irreducible, we define the worst-case hitting time \citep[Chapter 10]{levin_markov_2017} by
\begin{equation*}
    \thit(\pi) = \max_{s_0, s \in \S} \E^\pi_{s_0}[\tau_s].
\end{equation*}

\begin{lemma}
\label{lem:irreducible_deviation_span_bd}
Fix $\pi \in \PiSR$ such that $P_\pi$ is irreducible. Let $x \in \R^S$. If $x \geq \zero$ then
\begin{equation*}
    \spannorm{D_\pi x} \leq \thit(\pi) d_\pi x.
\end{equation*}
Also for general $x$ we have
\begin{equation*}
    \spannorm{D_\pi x} \leq \thit(\pi) (\max_s x(s) - d_\pi x).
\end{equation*}
\end{lemma}
\begin{proof}
The second conclusion clearly follows from the first by applying the first with $\max_s x(s)\one - x$. Hence now we assume $x \geq \zero$ and try to prove the first conclusion.

By \citet[Theorem 3.3]{meyerjr._role_1975}, for $s_0 \neq s$ we have
\begin{equation*}
    \E_{s_0}^\pi[\tau_s] = \frac{(D_\pi)_{ss} - (D_\pi)_{s_0s}}{d_\pi(s)}.
\end{equation*}
This rearranges to imply
\begin{equation*}
    d_\pi(s)\E_{s_0}^\pi[\tau_s] = (D_\pi)_{ss} - (D_\pi)_{s_0s},
\end{equation*}
which holds even if $s_0 = s$ since clearly both sides are $0$.
Consequently for any $s, s', i \in \S$,
\begin{equation*}
    (D_\pi)_{si}  - (D_\pi)_{s'i} = d_\pi(i)(\E_{s'}^\pi[\tau_i] -\E_{s}^\pi[\tau_i]).
\end{equation*}
Now letting $s, s'$ achieve the span of $D_\pi x$, we have
\begin{align*}
    \spannorm{D_\pi x} &= (D_\pi x)(s) - (D_\pi x)(s')\\
    &= \sum_{i \in \S} \left( (D_\pi)_{si}  - (D_\pi)_{s'i} \right) x(i)\\
    &=\sum_{i \in \S} d_\pi(i)(\E_{s'}^\pi[\tau_i] -\E_{s}^\pi[\tau_i])x(i)\\
    & \leq \sum_{i \in \S} d_\pi(i) \thit(\pi) x(i)
\end{align*}
as desired.
\end{proof}

\begin{lemma}
\label{lem:irreducible_sharpness}
Suppose that there exists $\pi \in \PiSR$ such that $\pi$ is gain-optimal and $P_\pi$ is irreducible. Then for any $q \in \R^{SA}$,
\begin{equation*}
    \dist(q, \Sol_r) \leq (1 + \thit(\pi))\spannorm{\Qop q - q}.
\end{equation*}
\end{lemma}
\begin{proof}

First we show value Bellman sharpness. Let $v \in \R^S$.
Now we argue that $\sch_\pi(v)$ is a Bellman solution. Let $h^\star \in \R^S$ be any state-Bellman solution, so $\Top h^\star = \rho^\star + h^\star$.
By this Bellman equation we have that
\begin{equation*}
    r_\pi + P_\pi h^\star \leq \Top(h^\star) = \rho^\star + h^\star,
\end{equation*}
so the vector $\rho^\star + h^\star -r_\pi - P_\pi h^\star $ is elementwise nonnegative. Also notice that
\begin{equation*}
    \Pinf_\pi (\rho^\star + h^\star -r_\pi - P_\pi h^\star) = \rho^\star + \Pinf_\pi h^\star - \rho^\pi - \Pinf_\pi h^\star = \zero
\end{equation*}
since $\Pinf_\pi r_\pi = \rho^\pi = \rho^\star$ because $\pi$ is gain-optimal, and $\Pinf_\pi P_\pi = \Pinf_\pi$. Therefore since the vector $\rho^\star + h^\star - r_\pi - P_\pi h^\star$ is nonnegative and has mean zero, it must be equal to $\zero$, so we have
\begin{equation*}
    r_\pi + P_\pi h^\star = h^\star + \rho^\star.
\end{equation*}
After rearranging and multiplying by $D_\pi$ we can obtain that
\begin{equation*}
    h^\star = D_\pi r_\pi + \Pinf_\pi h^\star.
\end{equation*}
Since $\pi$ is irreducible and thus $P_\pi$ is unichain, $\Pinf_\pi h^\star$ is a multiple of $\one.$ Hence also
\begin{equation*}
    \sch_\pi(v) = D_\pi r_\pi + \Pinf_\pi v
\end{equation*}
only differs from $h^\star$ by a multiple of $\one$ and so is also a Bellman solution.

Now using the identity from the proof of Lemma \ref{lem:sch_fixed_pol_pert_bound} that
\begin{equation*}
    \sch_\pi(v) - v = D_\pi(r_\pi + P_\pi v - v)
\end{equation*}
and then applying the second part of Lemma \ref{lem:irreducible_deviation_span_bd}, letting $g^\star = \rho^\star(s_0)$ for an arbitrary $s_0 \in \S$ (so $g^\star \one = \rho^\star$) we have
\begin{align*}
    \spannorm{\sch_\pi(v) - v} &= \spannorm{D_\pi(r_\pi + P_\pi v - v)} \\
    & \leq \thit(\pi) \left(\max_s (r_\pi + P_\pi v - v)(s) - g^\star \right) \\
    &\leq \thit(\pi) \left(\max_s (\Top(v)-v)(s) - g^\star \right)\\
    &\leq \thit(\pi) \left(\max_s (\Top(v)-v)(s) - \min_s (\Top(v)-v)(s) \right)\\
    &= \thit(\pi) \spannorm{\Top(v) - v}
\end{align*}
since $d_\pi (r_\pi + P_\pi v - v) = g^\star$, and then using that $g^\star \geq \min_s (\Top(v)-v)(s)$ by Lemma \ref{lem:puterman_gain_bound}.
Finally, by following the steps of Lemma \ref{lem:value-state-action-sharpness-equiv}, we thus have that $\Kerr \leq \thit(\pi) + 1$ as desired.
\end{proof}

\section{Proofs of auxiliary lemmas}
\label{app:auxiliary_lemmas}
In this section we prove Lemmas \ref{lem:certificate} and \ref{lem:bellman-linearization}.

\begin{proof}[Proof of Lemma~\ref{lem:certificate}]
Since $\Pinf^{\pi_q} P^{\pi_q} = \Pinf^{\pi_q}$, $\Mop q = \Pi_{\pi_q} q$, and $P^{\pi_q} = P \Pi_{\pi_q}$, we have
\begin{align*}
    \rho_f^{\pi_q} &= \Pi_{\pi_q} \Pinf^{\pi_q} f = \Pi_{\pi_q} \Pinf^{\pi_q}(f + P^{\pi_q} q - q) = \Pi_{\pi_q} \Pinf^{\pi_q}(f + P \Mop q - q) = \Pi_{\pi_q} \Pinf^{\pi_q} (\Qop_f q - q) \\
    &\geq \min_{sa} (\Qop_f q - q)(s,a)\one.
\end{align*}
For the other direction, letting $\pi^\star$ be a gain-optimal policy, we have
\begin{align*}
    \rho_f^{\star} &= \Pi_{\pi^\star} \Pinf^{\pi^\star} f = \Pi_{\pi^\star} \Pinf^{\pi^\star}(f + P^{\pi^\star} q - q) \leq \Pi_{\pi^\star} \Pinf^{\pi^\star}(f + P \Mop q - q) = \Pi_{\pi^\star} \Pinf^{\pi^\star} (\Qop_f q - q) \\
    &\leq \max_{sa} (\Qop_f q - q)(s,a)\one.
\end{align*}
Therefore
\begin{equation*}
    \min_{sa} (\Qop_f q - q)(s,a)\one \leq \rho_f^{\pi_q} \leq \rho^\star_f \leq \max_{sa} (\Qop_f q - q)(s,a) \one
\end{equation*}
which implies $\rho_f^{\pi_q} \geq \rho^\star_f - \spannorm{\Qop_f q  -q}$.
For the second part, we have
\begin{equation*}
    \spannorm{\Top_f v - v} = \spannorm{\Mop(f + P \Mop q) - \Mop q} \leq \spannorm{f + P \Mop q - q} = \spannorm{\Qop_f q - q}
\end{equation*}
by span-nonexpansiveness of $\Mop$.
\end{proof}

We also record the following related result which appears as \citet[Theorem 8.5.5]{puterman_markov_1994}. We note that the proof there holds for any finite MDP (despite the statement restricting to unichain MDPs).
\begin{lemma}
\label{lem:puterman_gain_bound}
    Let $v \in \R^S$ and suppose that $\pi \in \PiSR$ is greedy with respect to $r + Pv$. Then
    \begin{equation*}
        \min_s \left(\Top v - v \right)(s) \one \leq \rho^{\pi} \leq \rho^\star \leq \max_s \left(\Top v - v \right)(s)\one.
    \end{equation*}
\end{lemma}

Now we prove the linearization lemma.
\begin{proof}[Proof of Lemma \ref{lem:bellman-linearization}]
Let $\Delta = q_{1} - q_{2}$. For each $s \in \S$, choose
\begin{equation*}
 a_{\min}(s) \in \argmin_{a} \Delta(s,a),
 \qquad a_{\max}(s) \in \argmax_{a} \Delta(s,a),
\end{equation*}
and write $\ell_{s} = \Delta(s,a_{\min}(s))$, $u_{s} = \Delta(s,a_{\max}(s))$, and $m_{s} = (\Mop q_{1})(s) - (\Mop q_{2})(s)$. Taking maxima in
\begin{equation*}
 q_{2}(s,a) + \ell_{s} \leq q_{1}(s,a)
 \leq q_{2}(s,a) + u_{s}
\end{equation*}
gives $\ell_{s} \leq m_{s} \leq u_{s}$. With $\delta_{a}$ denoting the point mass at action $a$, define
\begin{equation*}
 \pi(\cdot \mid s) =
 \begin{cases}
  \delta_{a_{\min}(s)}, & \ell_{s} = u_{s}, \\
  \displaystyle\frac{u_{s} - m_{s}}{u_{s} - \ell_{s}} \delta_{a_{\min}(s)}
  + \displaystyle\frac{m_{s} - \ell_{s}}{u_{s} - \ell_{s}} \delta_{a_{\max}(s)},
  & \ell_{s} < u_{s}.
 \end{cases}
\end{equation*}
The weights are nonnegative and sum to one, and $\sum_{a} \pi(a \mid s) \Delta(s,a) = m_{s}$. Thus $\Mop q_{1} - \Mop q_{2} = \Pi_{\pi}\Delta$, and
\begin{equation*}
 \Qop_{f}q_{1} - \Qop_{f}q_{2}
 = P(\Mop q_{1} - \Mop q_{2})
 = P\Pi_{\pi}\Delta
 = P^{\pi}(q_{1} - q_{2}).
\end{equation*}
\end{proof}

\section{SAVIA+ with approximate comparators}\label{app:saviaplus}
In this section we provide a statement of the subroutine SAVIA+ and a proof of the refined and generalized Proposition~\ref{prop:saviaplus-approximate} characterizing its convergence.
First we state its implementation, combining \citet[Algorithms 1-3]{lee_nearoptimal_2025}, using exactly its sample sizes and stepsizes unchanged.

\begin{algorithm}[H]
\caption{$\SAVIAplus(f, x_{0}, \xi, \zeta)$ \citep[Algorithms 1-3]{lee_nearoptimal_2025}}\label{alg:saviaplus}
\small
\begin{algorithmic}[1]
 \Require Reward $f \in \R^{SA}$, anchor $x_{0} \in \R^{SA}$, error parameter $\xi > 0$, and failure parameter $\zeta \in (0, 1)$; a generative model for $P$
 \State Define $w_{t} = 5(t + 2) \log^{2}(t + 2)$ for all $t \geq 0$
 \For{$i = 0, 1, 2, \ldots$}
  \State Set $N_i = 2^{i}$, $\alpha_i = \zeta / w_{i}$, and $L = \log(2 SA(N_i + 1) / \alpha_i)$
  \State Set $y = f$ and $v_{\mathrm{prev}} = \zero$ \Comment{Restart from the same anchor $x_{0}$}
  \For{$k = 0, \ldots, N_i$}
   \State Set $b_{k} = k / (k + 2)$ and $q = (1 - b_{k}) x_{0} + b_{k} y$
   \State Compute $v(s) = \max_{a} q(s, a)$ and $d = v - v_{\mathrm{prev}}$
   \State Set $m = \max\{1, \lceil Lw_{k} \spannorm{d}^{2} / \xi^{2}\rceil\}$
   \For{each $(s, a) \in \S \times \A$} \Comment{Sampling subroutine}
    \State Set a running sum $u = 0$
    \For{$j = 1, \ldots, m$}
     \State Draw a sample $X \sim P_{sa}$, update $u \gets u + d(X)$, and discard $X$
    \EndFor
    \State Update $y(s, a) \gets y(s, a) + u / m$
   \EndFor
   \State Set $v_{\mathrm{prev}} = v$
  \EndFor
  \If{$\spannorm{y - q} \leq 14 \xi$}
   \State Set $\pi(s) \in \argmax_{a} q(s, a)$ greedy with respect to $q$
   \State \Return $(q, y, \pi)$.
  \EndIf
 \EndFor
\end{algorithmic}
\end{algorithm}

Algorithm~\ref{alg:saviaplus} returns an action bias $q$, a recursive Bellman estimate $y$, and a deterministic policy $\pi$ which is greedy with respect to $q$.

Now we prove Proposition \ref{prop:saviaplus-approximate}. We refer to the proof of \cite{lee_nearoptimal_2025}, specifically its arXiv v2 version.
We also first discuss a few points related to notation. We refer to each iteration of the outermost for loop (indexed by $i$) as a trial. The iterates generated within the next for loop (indexed by $k$) are written above without indices to make clear that the entire algorithm can be implemented in $O(SA)$ space, but for our analysis we define some equivalent immutable indexed quantities within each trial (in principle these should also be indexed by the trial $i$ to be fully immutable, but we decline to do so for notational simplicity). 
Each trial begins with $y_{-1} = f$ and $v_{-1} = \zero$. Then, for each $k = 0, \dots, N_i$, we define
\begin{align*}
    q_k &= \frac{2}{k+2}x_0 + \frac{k}{k+2} y_{k-1}, &  v_k &= \Mop q_k, \\
    d_k &= v_k - v_{k-1}, & m_k &= \max\left\{1, \left\lceil \frac{ L_i w_k\spannorm{d_k}^{2}}{\xi^{2}}\right\rceil\right\}, \\
    y_k &= y_{k-1} + \widehat{D}_k.
\end{align*}
Here $\widehat{D}_k \in \R^{SA}$ is the average of the $m_k$ samples of $d_k(X)$ with $X \sim P(\cdot \mid s,a)$ drawn within the innermost two for loops (indexed by $(s,a)$ and $j$, which are similarly written in the above algorithm to demonstrate that this sampling step can be implemented with $O(SA)$ space).

\begin{proof}[Proof of Proposition~\ref{prop:saviaplus-approximate}]
First we reestablish the concentration event used by \citet{lee_nearoptimal_2025}.
For each trial $i$, define the good concentration event
\begin{equation*}
    E_i = \{ \text{for all $0 \leq k \leq N_i$, }\infnorm{y_k - \Qop_f q_k} \leq \xi\}.
\end{equation*}
Letting $\mathcal{G}_{i-1}$ be the $\sigma$-algebra generated by the history prior to trial $i$, we have $\P(E_i \mid \mathcal{G}_{i-1}) \geq 1 -\alpha_i$ by \citet[Proposition 3.1]{lee_nearoptimal_2025}.
Since the weights $(w_i)_i$ are chosen to satisfy $\sum_{i=0}^\infty 1/w_i \leq \frac{1}{2}$, by a union bound we have that $\P(\cap_{i \geq 0} E_i) \geq 1 - \zeta/2 \geq 1-\zeta$. From here on, all calculations assume we are on the event $\cap_{i \geq 0} E_i$. Also note that under this event, if the final if statement succeeds with some $y_k, q_k$, then we have
\begin{equation*}
    \spannorm{\Qop_f q_k - q_k} \leq \spannorm{\Qop_f q_k - y_k} + \spannorm{y_k - q_k} \leq 2 \infnorm{\Qop_f q_k - y_k} + 14 \xi \leq 16 \xi.
\end{equation*}

Therefore the algorithm is correct when it returns, and it remains to show that it returns under the claimed sample budget and assumptions. Fix a trial number $i$ and consider the iterates generated on that trial.
Due to the assumption that the initialization $x_0$ satisfies $\Mop x_0 = \zero$, we have $d_0= \zero$ and thus $m_0 = 1$ and $y_0 = f = \Qop_f x_0$.
Now we handle the approximate comparator.
First we track the total displacement of the iterates from their initialization.
We define $q_{-1} = q_0$ for analytical convenience. For any $k \in \{0, \dots , N_i\}$, we have
\begin{align*}
    \spannorm{y_{k-1} - \bar q} &\leq \spannorm{y_{k-1} - \Qop_f q_{k-1}} + \spannorm{\Qop_f q_{k-1} - \Qop_f \bar q} + \spannorm{\Qop_f \bar q - \bar q} \\
    & \leq 2 \xi + \spannorm{q_{k-1} - \bar q} + \spannorm{\Qop_f \bar q - \bar q}
\end{align*}
where the second inequality uses the good event and span-nonexpansiveness of $\Qop_f$.
Then following the same steps as \citet[Lemma A.1]{lee_nearoptimal_2025} but with the approximate comparator $\bar q$, defining $\theta_k = \spannorm{q_k - \bar q}$, we obtain the recurrent relationship
\begin{equation*}
    \theta_k \leq \frac{2 \theta_0 + k \theta_{k-1} + 2k \xi + k\spannorm{\Qop_f \bar q - \bar q}}{k+2},
\end{equation*}
and so analogous induction steps imply that
\begin{equation}
    \theta_k \leq \theta_0 + \frac{k}{3}\left(2\xi + \spannorm{\Qop_f \bar q - \bar q} \right) \quad \text{and}\quad \spannorm{y_{k-1} - x_0} \leq 2\theta_0 + \frac{k+2}{3}\left(2\xi + \spannorm{\Qop_f \bar q - \bar q} \right). \label{eq:ref_pf_displacement_bd}
\end{equation}

Next we follow the steps of \citet[Lemma A.2]{lee_nearoptimal_2025} in bounding the distance $\spannorm{q_k - q_{k-1}}$ between successive iterates for $k \geq 1$.
Using the identity \citet[Lemma A.2, equation (9)]{lee_nearoptimal_2025} and combining it with~\eqref{eq:ref_pf_displacement_bd}, as well as the trivial bound $\spannorm{y_k - y_{k-1}} \leq \spannorm{d_k} = \spannorm{v_k - v_{k-1}}$ which implies $\spannorm{y_k - y_{k-1}} \leq \spannorm{q_k - q_{k-1}}$ by span-nonexpansiveness of $\Mop$, we have
\begin{align*}
    k(k+1) \spannorm{q_k - q_{k-1}} \leq k(k-1) \spannorm{q_{k-1} - q_{k-2}} + \frac{4 \theta_0 k }{k+1} + \frac{2k}{3}\left( 2 \xi +\spannorm{\Qop_f \bar q - \bar q} \right).
\end{align*}
Following analogous steps as within \citet[Lemma A.2]{lee_nearoptimal_2025} to solve this recurrence, we obtain
\begin{align*}
    \spannorm{q_k - q_{k-1}} &\leq \frac{4 \theta_0}{k+1} + \frac{1}{3}\left( 2 \xi + \spannorm{\Qop_f \bar q - \bar q} \right).
\end{align*}
Since $\spannorm{\Qop_f \bar q - \bar q} \leq \xi$ this also implies
\begin{equation}
    \spannorm{d_k} \leq \spannorm{q_k - q_{k-1}} \leq \frac{4 \theta_0}{k+1} + \frac{1}{3}\left( 2 \xi + \xi \right) = \frac{4 \theta_0}{k+1} + \xi. \label{eq:ref_pf_dk_bd}
\end{equation}

Now we can finally bound the fixed-point residual and thus reason about which trial will be accepted.
By rearranging the iterate update we have that
\begin{equation*}
    y_{N_i} - q_{N_i} = y_{N_i} - y_{N_i-1} + \frac{2}{N_i+2}(y_{N_i-1} - x_0).
\end{equation*}
Hence by rearranging and using the above bounds (and again the fact that $\spannorm{y_{N_i} - y_{N_i-1}} \leq \spannorm{q_{N_i} - q_{N_i - 1}}$), we obtain that
\begin{align*}
    \spannorm{y_{N_i} - q_{N_i}} &\leq \spannorm{q_{N_i} - q_{N_i - 1}} + \frac{2}{N_i+2}\spannorm{y_{N_i-1} - x_0} \\
    & \leq \frac{4 \theta_0}{N_i+1} + \frac{1}{3}\left( 2 \xi + \spannorm{\Qop_f \bar q - \bar q} \right) + \frac{2}{N_i+2}2\theta_0 + \frac{2}{N_i+2}\frac{N_i+2}{3}\left(2\xi + \spannorm{\Qop_f \bar q - \bar q} \right) \\
    & \leq \frac{8 \spannorm{x_0 - \bar q}}{N_i + 1} + 3 \xi.
\end{align*}
From this bound, we see that if $N_i \geq \max\{1, \spannorm{x_0 - \bar q}/\xi\}$ then the if statement at the end of the trial will succeed (if trial $i$ occurs). Since $N_i$ is a power of $2$, we are guaranteed that the first such successful trial $i^\star$ satisfies $N_{i^\star} \leq 2\max\{1, \spannorm{x_0 - \bar q}/\xi\}$.

Now we handle the refinement for the exact comparator case where $\spannorm{\Qop_f \bar q - \bar q} = 0$.
We split into two cases based on the value of $\theta_0 = \spannorm{\bar q - x_0}$. Firstly, if $\theta_0 > \xi$, then by~\eqref{eq:ref_pf_displacement_bd} we have
\begin{equation*}
    \spannorm{q_{N_{i^\star}} - x_0} \leq \spannorm{q_{N_{i^\star}} - \bar q} + \spannorm{\bar q - x_0} \leq 2\theta_0 + \frac{2}{3}\xi N_{i^\star} \leq 2\theta_0 + \frac{4}{3}\theta_0 \leq 4\theta_0
\end{equation*}
where we used that $N_{i^\star} \leq 2\max\{1, \spannorm{x_0 - \bar q}/\xi\} \leq 2 \theta_0/\xi$.
In the alternative case that $\theta_0 \leq \xi$, then the first trial will succeed so $i^\star = 0$ and $N_{i^\star} = 1$. In this case we can directly conclude that
\begin{equation*}
    \spannorm{q_1 - x_0} = \spannorm{\frac{2}{3}x_0 + \frac{1}{3}f - x_0} = \frac{1}{3}\spannorm{x_0 - f}
\end{equation*}
and then, since $\Mop x_0 = \zero$ and $\spannorm{\Qop_f \bar q - \bar q}= 0$,
\begin{align*}
    \spannorm{f - x_0} &= \spannorm{f + P \Mop x_0 - x_0} = \spannorm{\Qop_f x_0 - x_0} \\
    &\leq \spannorm{\Qop_f x_0 -\Qop_f \bar q} + \spannorm{\Qop_f \bar q - \bar q} + \spannorm{\bar q - x_0} \\
    & \leq 2\spannorm{x_0 - \bar q}. 
\end{align*}
Hence in either case we have $\spannorm{q_{N_{i^\star}} - x_0} \leq 4 \spannorm{x_0 - \bar q}$.

Finally we bound the total number of samples used in trial $i$.
We reuse \citet[Equation (11)]{lee_nearoptimal_2025} but with the sharper bounds $m_0 = 1$ and $m_k \leq 1 + L_i w_k \spannorm{d_k}^2 \xi^{-2}$ with the bound~\eqref{eq:ref_pf_dk_bd} on $\spannorm{d_k}$ to obtain that the number of samples is bounded by
\begin{equation*}
    CSA \left[N_i + 1 + L_i \frac{\theta_0^2}{\xi^2} \log^3(N_i + 2) + L_i N_i^2 \log^2(N_i + 2) \right].
\end{equation*}
Finally, since the final trial $i^\star$ satisfies $N_{i^\star} \leq1 +  2 \theta_0/\xi$ and $i \leq i^\star$, we have $L_i, \log(N_i + 2) \leq C \log(eSA(1+D/\xi)/\zeta)$ so the above is bounded by $CSA (1 + \theta_0^2/\xi^2)\log^4(eSA(1+D/\xi)/\zeta)$. Finally summing over the $i^\star = \log_2 N_{i^\star} \leq \log(eSA(1+D/\xi)/\zeta)$ trials, we obtain the claimed sample complexity. Finally, the fact that the algorithm terminates almost surely (including outside the concentration event) follows immediately from \citet[Proposition 3.3]{lee_nearoptimal_2025} since the algorithm is unchanged (and we assume the MDP is weakly communicating).
\end{proof}

\section{Exact Bellman evaluations proofs}\label{app:exact-halpern}

This appendix proves Theorem~\ref{thm:relaxed-value-iteration}, and then presents the algorithm behind Theorem~\ref{thm:restarted-halpern} and gives its proof.
In all proofs in this section, since we make use of the results of \citet[Theorem 1]{cominetti_rate_2014} and \citet[Section 4]{contreras_optimal_2023} which formally require normed spaces and operators over them with fixed points (rather than seminorms and the shift by $\ext \rho^\star$), we treat $\Qop$ as an operator over the quotient space $\R^{SA} / \{c \one : c \in \R\}$. We still write $\spannorm{\cdot}$ but note that it becomes a norm over this space and also that Bellman solutions become literal fixed points. Note that $\Qop$ is still nonexpansive with respect to $\spannorm{\cdot}$.

\subsection{Relaxed value iteration}

\begin{proof}[Proof of Theorem~\ref{thm:relaxed-value-iteration}]
Fix an integer $k \geq 0$. By Lemma~\ref{lem:solution-distance-attainment}, let $\bar q$ be the nearest fixed point to $q_{k}$ by $\spannorm{\cdot}$. By the span-nonexpansivity of $\Qop$, letting $W = \{q : \spannorm{q - \bar q} \leq \spannorm{q_k - \bar q}\}$, we have that $\Qop (W) \subseteq W$. 
Therefore applying \citet[Theorem 1]{cominetti_rate_2014} to the trajectory starting at $q_{k}$ and treating $\Qop$ as an operator $W \to W$, since the diameter of $W$ is bounded by $2 \spannorm{q_k - \bar q}$, for every integer $m \geq 1$ we have
\begin{equation*}
    \spannorm{\Qop q_{k+m} - q_{k+m}} \leq \frac{2 \spannorm{q_k - \bar q}}{\sqrt{\pi m / 4} } \leq \frac{4 \Kerr}{\sqrt{\pi m}} \spannorm{\Qop q_{k} - q_{k}}
\end{equation*}
where the second inequality is by Bellman sharpness. (In this subsection only, we use $\pi$ to refer to the numerical constant.)
Therefore choosing $m = \left\lceil 64 \Kerr^{2}/\pi \right\rceil \leq 22 \Kerr^{2}$ (where the inequality is because $\Kerr \geq 1$), the residual halves after at most $m$ iterations. Also the residual is non-increasing by the span nonexpansivity of $\Qop$. Consequently we have for any $k \geq 0$ that
\begin{align*}
    \spannorm{\Qop q_k - q_k} &\leq 2^{-\lfloor k/m \rfloor} \spannorm{\Qop q_0 - q_0} \leq 2\exp \left(-\frac{(\log 2) k}{m}\right) \spannorm{\Qop q_0 - q_0} \\
    &\leq 2\exp \left(-\frac{(\log 2) k}{22 \Kerr^{2}}\right) \spannorm{\Qop q_0 - q_0}.
\end{align*}
\end{proof}

\subsection{Restarted Halpern iteration}

We use Halpern's iteration with anchor weights $\frac{2}{k+2}$, as suggested by \citet[Section 4]{contreras_optimal_2023}. This is the state-action analogue of the anchored value iteration of \cite{lee_optimal_2025}.
While Halpern by itself yields a residual convergence rate of $O \left( \frac{\spannorm{\bar q - q_0}}{k}\right)$ where $\bar q$ is some Bellman solution, by combining with Bellman sharpness the residual halves after $O(\Kerr)$ iterations. While repeating this subroutine would already yield the desired geometric convergence bound, this algorithm needs to know the Bellman conditioning $\Kerr$ (because the Halpern iteration uses nonconstant stepsizes and also the anchor point must be reset). To overcome this limitation, Algorithm \ref{alg:restarted-halpern} below uses Halpern iteration but restarts after the residual is observed to halve, at which point both the stepsizes and anchor point are reset.

\begin{algorithm}[H]
\caption{Halpern iteration with residual-based restarting}
\label{alg:restarted-halpern}
\begin{algorithmic}[1]
 \Require Initial vector $q_{0}$
 \State $k \gets 0$
 \State $q_{\mathrm{anchor}} \gets q_{0}$, $y \gets \Qop q_{0}$, $R \gets \spannorm{y - q_{\mathrm{anchor}}}$
 \Loop
  \State $m \gets 0$,  $R' \gets R$ \Comment{$m$ counts inner iterations}
  \While{$R' > R / 2$}
   \State $q_{k+1} \gets \frac{2}{m + 3} q_{\mathrm{anchor}} + \frac{m + 1}{m + 3} y$
   \State $y \gets \Qop q_{k+1}$, $R' \gets \spannorm{y - q_{k+1}}$, $m \gets m + 1$, $k \gets k + 1$
  \EndWhile
  \State $q_{\mathrm{anchor}} \gets q_k, R \gets R'$. \Comment{note we keep $y = \Qop q_{\mathrm{anchor}}$ for the next epoch}
 \EndLoop
\end{algorithmic}
\end{algorithm}
Here $y$ is used to explicitly cache the Bellman evaluations. Also for completeness, if ever $\spannorm{\Qop q_k - q_k} = 0$ then we terminate the algorithm and define $q_t = q_k$ for all $t \geq k$.

\begin{proof}
Our proof is based on lower-bounding the number of times that the residual halving is triggered.
Suppose that the inner loop is reached at some value of $k$. By Lemma \ref{lem:solution-distance-attainment} let $\bar q$ be a Bellman solution satisfying $\spannorm{q_k - \bar q} = \dist(q_k, \Sol_r)$. After $m$ inner iterations, by the results of \citet[Section 4]{contreras_optimal_2023} (and implicitly restricting the domain of $\Qop$ to the ball of radius $\dist(q_k, \Sol_r)$ to define a space with bounded diameter, in the same way as the previous proof) we have
\begin{equation*}
    \spannorm{\Qop q_{k+m} - q_{k+m}} \leq \frac{4}{m+1} 2\spannorm{q_k - \bar q} \leq \frac{8 \Kerr}{m+1} \spannorm{\Qop q_k - q_k}
\end{equation*}
where the second inequality is by Bellman sharpness. This implies that the residual halving test within Algorithm \ref{alg:restarted-halpern} will be triggered after at most $M = \lceil 16 \Kerr \rceil \leq 17 \Kerr$ inner iterations, terminating the inner loop.
Additionally, by Lemma \ref{lem:halpern_residual_upper_bound} after any number of inner iterations the residual is no larger than it was at the beginning of the inner loop.
Therefore for any $k \geq 0$ we have that
\begin{align*}
    \spannorm{\Qop q_k - q_k} &\leq 2^{- \lfloor k/M \rfloor} \spannorm{\Qop q_0 - q_0} \leq 2 \exp \left( -\frac{(\log 2) k}{M}\right) \spannorm{\Qop q_0 - q_0} \\
    & \leq 2 \exp \left( -\frac{(\log 2) k}{17 \Kerr}\right) \spannorm{\Qop q_0 - q_0}.
\end{align*}
\end{proof}

The following lemma, which holds for Halpern iteration with general nonexpansive operators, shows that the fixed-point residual is never larger than the initial residual. We believe that this fact may already be known, but were unable to locate a reference.
\begin{lemma}
    \label{lem:halpern_residual_upper_bound}
    Let $C$ be a convex subset of a normed vector space with norm $\norm{\cdot}$ and suppose that $T :C \to C$ is a nonexpansive operator with respect to $\norm{\cdot}$. Let $x_0 \in C$ and define, for all integers $k \geq 0$,
    \begin{equation*}
        x_{k+1} = \frac{2}{k+3}x_0 + \frac{k+1}{k+3} Tx_k.
    \end{equation*}
    Then
    \begin{equation*}
        \norm{Tx_k - x_k} \leq \norm{Tx_0 - x_0}
    \end{equation*}
    for all $k \geq 0$.
\end{lemma}
\begin{proof}
    We define, for any $k \geq 1$, the potential function $E_k = \norm{x_k - x_{k-1}} + \frac{2}{k+2} \norm{x_0 - T x_{k-1}}$.
    Now we state some standard bounds used in the analysis of Halpern iteration, which all appear in \citet{leustean_rates_2007} who in turn cite \citet{xu_iterative_2002, xu_viscosity_2004}, but we provide proofs for completeness.
    Firstly,
    \begin{align*}
        \norm{x_0 - T x_{k}} &= \norm{x_0 - T x_{k-1} + Tx_{k-1} - T x_{k}} \leq \norm{x_0 - T x_{k-1}} + \norm{ Tx_{k-1} - T x_{k}} \\
        &\leq \norm{x_0 - T x_{k-1}} + \norm{ x_{k-1} -  x_{k}}
    \end{align*}
    where the final inequality is by nonexpansiveness.
    Next,
    \begin{align*}
        \norm{x_{k+1} - x_{k}} &= \norm{\frac{2}{k+3}x_0 + \frac{k+1}{k+3} Tx_k - \frac{2}{k+2}x_0 - \frac{k}{k+2} Tx_{k-1}} \\
        &= \norm{\frac{2}{(k+2)(k+3)} (Tx_k - x_0) + \frac{k}{k+2}\left(Tx_k - Tx_{k-1} \right)} \\
        & \leq \frac{2}{(k+2)(k+3)} \norm{Tx_k - x_0} + \frac{k}{k+2} \norm{x_k - x_{k-1}}.
    \end{align*}

    Now combining these to bound $E_{k+1}$, we have
    \begin{align*}
        E_{k+1} &= \norm{x_{k+1} - x_{k}} + \frac{2}{k+3} \norm{x_0 - T x_{k}} \\
        & \leq \frac{2}{(k+2)(k+3)} \norm{Tx_k - x_0} + \frac{k}{k+2} \norm{x_k - x_{k-1}} + \frac{2}{k+3} \norm{x_0 - T x_{k}} \\
        &= 2\frac{1 + k+2}{(k+2)(k+3)} \norm{x_0 - T x_{k}} + \frac{k}{k+2} \norm{x_k - x_{k-1}} \\
        &= \frac{2}{k+2} \norm{x_0 - T x_{k}} + \frac{k}{k+2} \norm{x_k - x_{k-1}} \\
        & \leq \frac{2}{k+2} \norm{x_0 - T x_{k-1}} + \norm{x_k - x_{k-1}} = E_k
    \end{align*}
    where each of the inequality steps were by the above two inequalities.

    Therefore by induction we have $E_k \leq E_1$ for all $k \geq 1$, and clearly
    \begin{equation*}
        E_1 = \norm{x_1 - x_0} + \frac{2}{3} \norm{x_0 - T x_0} = \norm{Tx_0 - x_0}.
    \end{equation*}
    Finally, since
    \begin{align*}
        \norm{T x_k - x_k} &\leq \norm{T x_k - T x_{k-1}} + \norm{Tx_{k-1} - x_k} \\
        &= \norm{T x_k - T x_{k-1}} + \norm{Tx_{k-1} - \frac{2}{k+2} x_0  - \frac{k}{k+2}Tx_{k-1}} \\
        & \leq \norm{x_k - x_{k-1}} + \frac{2}{k+2} \norm{Tx_{k-1} - x_0} = E_k,
    \end{align*}
    this completes the proof.
\end{proof}

\section{Value Bellman sharpness lemmas}
\begin{lemma}
\label{lem:value-state-action-sharpness-equiv}
    Letting $\Kerr$ and $\Kerr_V$ be the Bellman conditioning and value-Bellman conditioning parameters satisfying~\eqref{eq:global-error-bound} and~\eqref{eq:value-bellman-sharpness-bound}, respectively, we have
    \begin{equation*}
        \Kerr_V \leq \Kerr \leq \Kerr_V + 1.
    \end{equation*}
\end{lemma}
\begin{proof}
    First we show that $\Kerr_V \leq \Kerr$. For any $v \in \R^S$, define $q_v := r + P v + \ext(v - \Top v)$. 
    We have constructed $q_v$ so that
    \begin{align*}
        \Mop q_v = \Mop \left( r + P v + \ext(v - \Top v) \right) = \Mop (r + P v) + v - \Top v = v
    \end{align*}
    and also
    \begin{align}
        \Qop q_v - q_v &= r + P \Mop q_v - q_v \nonumber \\
        &= r + P v - q_v \nonumber \\
        &= r + P v - (r + P v + \ext(v - \Top v)) \nonumber \\
        &= \ext(\Top v - v). \label{eq:sharpness_equiv_lem_residual_pres}
    \end{align}
    Note that for any $z \in \Sol_r$ we have $M z \in \mathcal{H}_r$.
    Using this fact in the first inequality below, we have
    \begin{align*}
        \inf_{h \in \mathcal{H}_r} \spannorm{h - v} &\leq \inf_{z \in \Sol_r} \spannorm{\Mop z - v} \\
        &= \inf_{z \in \Sol_r} \spannorm{\Mop z - \Mop q_v} \\
        & \leq \inf_{z \in \Sol_r} \spannorm{z - q_v} \\
        & \leq \Kerr \spannorm{\Qop q_v - q_v} \\
        &= \Kerr\spannorm{\ext(\Top v - v)} = \Kerr\spannorm{\Top v - v},
    \end{align*}
    where the second inequality is by span-nonexpansiveness of $\Mop$, the third inequality is Bellman sharpness, and the final line is from~\eqref{eq:sharpness_equiv_lem_residual_pres}.
    Therefore $\Kerr_V \leq \Kerr$.

    Next we show that $\Kerr \leq \Kerr_V + 1$. For any $q \in \R^{SA}$, define $v_q := \Mop q$ and note that
    \begin{equation*}
        \spannorm{\Top v_q - v_q} = \spannorm{\Mop (r + P \Mop q) - \Mop q} \leq \spannorm{r + P \Mop q - q} = \spannorm{\Qop q - q}.
    \end{equation*}
    Also note that for any $h \in \mathcal{H}_r$ we have $r + Ph  \in \Sol_r$. 
    Then
    \begin{align*}
        \inf_{z \in \Sol_r} \spannorm{z - q} &\leq \inf_{h \in \mathcal{H}_r} \spannorm{r + Ph - q} \\
        & \leq \inf_{h \in \mathcal{H}_r} \spannorm{r + P \Mop q - q} + \spannorm{Ph - P \Mop q} \\
        & \leq \spannorm{r + P \Mop q - q} + \inf_{h \in \mathcal{H}_r} \spannorm{h - v_q} \\
        & \leq \spannorm{r + P \Mop q - q} + \Kerr_V \spannorm{\Top v_q - v_q} \\
        & \leq \spannorm{r + P \Mop q - q} + \Kerr_V \spannorm{\Qop q - q} \\
        &= (1 + \Kerr_V)\spannorm{\Qop q - q}
    \end{align*}
    where in the third inequality we used span-nonexpansiveness of $P$. Therefore $\Kerr \leq \Kerr_V + 1$.
\end{proof}

\begin{lemma}
    \label{lem:multistep-span-contraction-sharpness-bound}
    For an integer $K \geq 1$ and $\alpha \in [0, 1)$, suppose that $\Top$ is a $(K, \alpha)$-multistep span contraction.
    Then $\Kerr_V \leq \frac{K}{1-\alpha}$.
\end{lemma}
\begin{proof}
Let $h^\star$ be an optimal bias and let $h \in \R^S$.
By telescoping and also using that $\Top^{K}h^{\star} = h^{\star} + K \rho^{\star}$ and $\rho^\star$ is constant, we have
\begin{align*}
 \spannorm{h - h^{\star}}
 &= \spannorm{\Top^{K}h - h^{\star}
       + \sum_{k = 0}^{K - 1}(\Top^{k}h - \Top^{k + 1}h)} \\
 &= \spannorm{\Top^{K}h - \Top^{K}h^{\star}
       + \sum_{k = 0}^{K - 1}(\Top^{k}h - \Top^{k + 1}h)} \\
 &\leq \spannorm{\Top^{K}h - \Top^{K}h^{\star}}
       + \sum_{k = 0}^{K - 1}\spannorm{\Top^{k}h - \Top^{k + 1}h} \\
 &\leq \alpha\spannorm{h - h^{\star}}
       + K\spannorm{\Top h - h}.
\end{align*}
The final inequality uses span nonexpansiveness of $\Top$ (on all $K$ terms). After rearranging, we obtain
\begin{equation*}
 \spannorm{h - h^{\star}}
 \leq \frac{K}{1 - \alpha}\spannorm{\Top h - h}.
\end{equation*}
Hence $\Kerr_V \leq \frac{K}{1-\alpha}$.
\end{proof}

\end{document}